%% file: 0.main.tex
\documentclass{article}

\PassOptionsToPackage{table}{xcolor}

\usepackage{tabularx}
\usepackage{array}
\usepackage{microtype}
\usepackage{graphicx}
\usepackage{subcaption}
\usepackage{booktabs}
\usepackage[utf8]{inputenc} 
\usepackage[T1]{fontenc}    
\usepackage{hyperref}       
\usepackage{url}            
\usepackage{amsfonts}       
\usepackage{nicefrac}       
\usepackage{xcolor}         
\usepackage{amssymb}
\usepackage{multirow}
\usepackage[normalem]{ulem}
\useunder{\uline}{\ul}{}
\usepackage{makecell}
\usepackage{enumitem}
\usepackage{amsmath}
\usepackage{float}
\usepackage{placeins}
\usepackage[most]{tcolorbox}
\usepackage{tikz}
\usepackage{fontawesome5}
\usetikzlibrary{arrows.meta,positioning,calc,shapes.geometric,fit,backgrounds,decorations.pathmorphing,shadows,patterns,fadings}

\input{figures/tikz_style}

\usepackage[accepted]{icml2026}
\hypersetup{pdfsubject={Scientific ideation with large language models}}  

\usepackage{mathtools}
\usepackage{amsthm}

\usepackage[capitalize,noabbrev]{cleveref}

\theoremstyle{plain}

\theoremstyle{definition}

\theoremstyle{remark}

\definecolor{cbcConcept}{HTML}{1F4E79}
\definecolor{cbcDeepen}{HTML}{8E44AD}
\definecolor{cbcShift}{HTML}{C0392B}
\definecolor{cbcTool}{HTML}{B9770E}
\definecolor{cbcResult}{HTML}{7D6608}

\newcommand{\tagConcept}[1]{\textcolor{cbcConcept}{\textbf{<#1>}}}
\newcommand{\tagDeepen}[1]{\textcolor{cbcDeepen}{\textbf{<#1>}}}
\newcommand{\tagShift}[1]{\textcolor{cbcShift}{\textbf{<#1>}}}
\newcommand{\tagTool}[1]{\textcolor{cbcTool}{\textbf{<#1>}}}
\newcommand{\tagResult}[1]{\textcolor{cbcResult}{\textbf{<#1>}}}

\newcommand{\resultblock}[1]{%
  \colorbox{yellow!20}{%
    \parbox{\dimexpr\linewidth-2\fboxsep}{#1}%
  }%
}

\usepackage{xspace}

\icmltitlerunning{CreaThink: Teaching LLMs How to Think Creatively for Scientific Ideation}

\begin{document}
\raggedbottom

\twocolumn[
  \icmltitle{CreaThink: Teaching LLMs How to Think Creatively for Scientific Ideation}

  \icmlsetsymbol{intern}{\dag}

  \begin{icmlauthorlist}
    \icmlauthor{Keyu Zhao}{ee,intern}
    \icmlauthor{Qingbin Zeng}{ee,intern}
    \icmlauthor{Fengli Xu}{ee}
    \icmlauthor{Fanjin Zhang}{ruc}
    \icmlauthor{Yong Li}{ee}
    \icmlauthor{Jie Tang}{cs}
  \end{icmlauthorlist}

  \icmlaffiliation{ee}{Department of Electronic Engineering, Tsinghua University}
  \icmlaffiliation{cs}{Department of Computer Science and Technology, Tsinghua University}
  \icmlaffiliation{ruc}{School of Information, Renmin University of China}
  \icmlcorrespondingauthor{Fengli Xu}{fenglixu@tsinghua.edu.cn}

  \icmlkeywords{Scientific Ideation, Large Language Models, Reasoning, Automated Research}

  \vskip 0.3in
]

\makeatletter\renewcommand{\Notice@String}{}\makeatother
\printAffiliationsAndNotice{\textsuperscript{\dag}Work was done when interned at Z.ai.}

\begin{abstract}
Scientific ideation sets the direction of a research project and is the starting point of automated research systems.
Existing methods either wrap the model in workflows that imitate the visible process of human ideation or train it to map a research gap directly to an idea.
Both tell the model to think but not how to think, so the reasoning behind an idea stays unstructured and the idea it produces is often vague.
Drawing on how scientists actually think, we propose \textbf{CreaThink}, which teaches a language model how to think by turning the methods of creative thought into typed cognitive operations of its own reasoning.
Six operators, three that deepen the idea under consideration and three that move the reasoning to a new one, make every step a declared and checkable move, and the mechanism the reasoning converges on is written into a full proposal.
Learning to think this way requires training trajectories, yet ideation has no verifiable answer to certify them, so we construct a trajectory dataset by oracle-guided synthesis: a teacher reasons from a published paper's research gap toward its idea, using the paper only as navigation under anti-leakage constraints, and fine-tuning on the surviving trajectories yields a model that thinks with these operations natively.
\textbf{CreaThink} outperforms all baselines on every InnoEval dimension and raises the total by \textbf{8.9\%}, achieves the best overall score on LiveIdeaBench with a \textbf{9.2\%} gain in originality, and distills into an 8B model that surpasses all same-backbone baselines by \textbf{18.7\%}.
\end{abstract}

\input{1.intro}
\input{2.Related}
\input{3.Methods}
\input{4.Experiments}

\input{5.Conclusion}

\section*{Impact Statements}
This work aims to improve the quality of machine-generated scientific hypotheses.
Systems that propose research directions at scale carry a dual risk: they may
flood the literature with plausible but shallow proposals, and they may inherit and
amplify the topical biases of the corpora they learn from. Our oracle-guided
pipeline synthesizes trajectories from already-published work, which makes this bias
concrete: the operator statistics and concept vocabulary reflect the computer
science literature we drew from, and transfer to other fields should be validated
rather than assumed. We also stress that the evaluations in this paper are
LLM-judge-based. They are useful for relative comparison but are not a substitute
for expert human assessment or for actually executing the proposed research, and
recent work shows that an apparent novelty advantage can shrink once ideas are
carried through to execution.

\bibliography{reference}
\bibliographystyle{icml2026}

\clearpage
\appendix
\crefalias{section}{appendix}
\crefalias{subsection}{appendix}
\crefalias{subsubsection}{appendix}
\input{6.appendix}

\end{document}

%% file: figures/tikz_style.tex
\definecolor{pWarmBg}{HTML}{FFF8EA}\definecolor{pWarm}{HTML}{E2B866}
\definecolor{pBlueBg}{HTML}{EFF5FC}\definecolor{pBlue}{HTML}{8DB2DC}
\definecolor{pLilacBg}{HTML}{F6F1FB}\definecolor{pLilac}{HTML}{BBA2DA}
\definecolor{pGreenBg}{HTML}{EFF8F1}\definecolor{pGreen}{HTML}{8CC79B}
\definecolor{cNode}{HTML}{DCEBFA}\definecolor{cNodeD}{HTML}{2F6DB5}\definecolor{cInk}{HTML}{1F3B57}
\definecolor{cDeep}{HTML}{8A5CC2}\definecolor{cDeepL}{HTML}{EFE6FA}
\definecolor{cShift}{HTML}{DD6440}\definecolor{cShiftL}{HTML}{FCE6DD}
\definecolor{cTool}{HTML}{C98F1E}\definecolor{cToolL}{HTML}{FBEFD3}
\definecolor{cGood}{HTML}{3B9558}\definecolor{cGoodL}{HTML}{E2F3E6}
\definecolor{cBad}{HTML}{C8473A}
\definecolor{cGrey}{HTML}{8F98A3}\definecolor{cGreyL}{HTML}{EEF1F4}
\tikzset{
  panel/.style={draw=#1,dashed,line width=0.7pt,rounded corners=6pt,inner sep=5pt},
  ptitle/.style={font=\footnotesize\bfseries,text=cInk,fill=white,draw=#1,rounded corners=3pt,
                 line width=0.6pt,inner xsep=5pt,inner ysep=2pt},
  cnode/.style={draw=cNodeD,fill=cNode,rounded corners=5pt,line width=0.7pt,
                font=\scriptsize\bfseries,text=cInk,inner xsep=4pt,inner ysep=3pt,align=center},
  dbox/.style={draw=cDeep,fill=cDeepL,rounded corners=3pt,line width=0.6pt,
               font=\tiny,text=cDeep!70!black,inner sep=2.5pt,align=center},
  sbox/.style={draw=cShift,fill=cShiftL,rounded corners=3pt,line width=0.6pt,
               font=\tiny,text=cShift!70!black,inner sep=2.5pt,align=center},
  tbox/.style={draw=cTool,fill=cToolL,rounded corners=3pt,line width=0.6pt,
               font=\tiny,text=cTool!60!black,inner sep=2.5pt,align=center},
  gbox/.style={draw=cGood,fill=cGoodL,rounded corners=5pt,line width=0.7pt,
               font=\scriptsize\bfseries,text=cGood!60!black,inner xsep=4pt,inner ysep=3pt,align=center},
  wbox/.style={draw=cGrey!70,fill=white,rounded corners=3pt,line width=0.5pt,
               font=\tiny,text=cInk,inner sep=2.5pt,align=center},
  sarr/.style={-{Stealth[length=1.7mm,width=1.4mm]},cShift,line width=0.9pt},
  darr/.style={-{Stealth[length=1.4mm,width=1.2mm]},cDeep,line width=0.7pt,dashed},
  garr/.style={-{Stealth[length=1.5mm,width=1.3mm]},cGrey,line width=0.7pt},
  barr/.style={-{Stealth[length=2.2mm,width=2mm]},cNodeD!60,line width=1.6pt},
  lbl/.style={font=\tiny,text=cInk!80},
}

\tikzset{fatbend/.style={fatArrow={#1}{2.6pt}{-90},rounded corners=5pt}}
\definecolor{gBlue}{HTML}{5B9BE6}\definecolor{gRed}{HTML}{EE7468}\definecolor{gGold}{HTML}{E0AE4E}
\definecolor{gGreen}{HTML}{5DB37A}\definecolor{gPurple}{HTML}{9C7BD3}\definecolor{gGrey}{HTML}{A9B1BA}
\tikzfading[name=fadeTail, left color=transparent!92, right color=transparent!0]
\tikzset{
  fatArrow/.style n args={3}{draw=#1, line width=#2, line cap=butt,
      -{Triangle[length=2.0*#2,width=2.5*#2]}, path fading=fadeTail, fit fading=true,
      fading angle=#3},
  fatR/.style 2 args={fatArrow={#1}{#2}{0}},
  fatL/.style 2 args={fatArrow={#1}{#2}{180}},
  fatD/.style 2 args={fatArrow={#1}{#2}{-90}},
  fatU/.style 2 args={fatArrow={#1}{#2}{90}},
  dpanel/.style={draw=#1,dashed,line width=0.8pt,rounded corners=8pt,
      postaction={pattern=dots,pattern color=#1!28}},
  ttl/.style={font=\sffamily\bfseries,text=black!72,inner sep=1pt},
  sttl/.style={font=\sffamily\scriptsize,text=black!55,inner sep=1pt},
}

%% file: 1.intro.tex
\section{Introduction}

\begin{figure}[t]
    \centering
    \includegraphics[width=\linewidth]{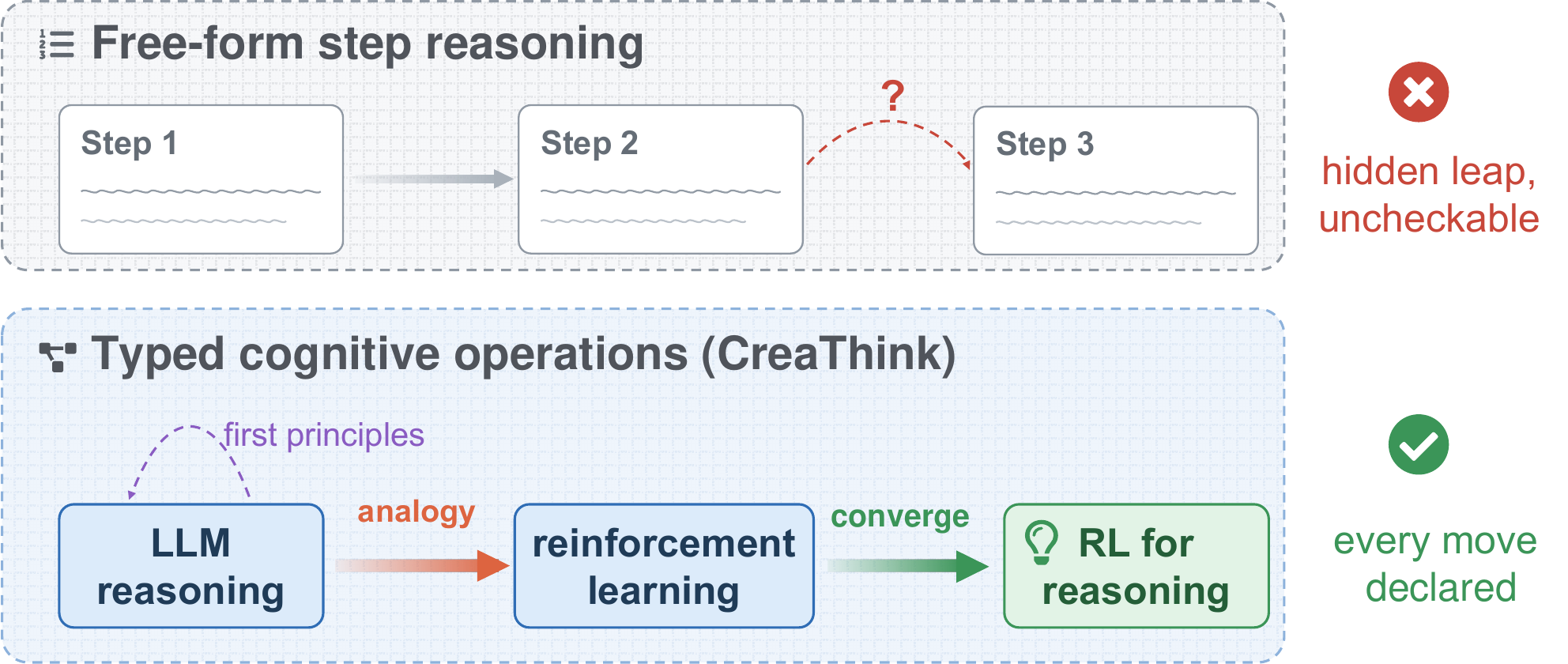}
    \caption{Two ways to reason toward an idea. A free-form step can hide a whole leap of
    thought, and ideation offers no verifier to catch it. CreaThink makes every step a typed cognitive
    operation, such as first principles, cross analogy or convergence, so each move is declared,
    checkable and trainable.}
    \label{fig:insight}
\end{figure}

Automated research has drawn growing attention as language-model agents learn to carry a
project from literature review through experiments to a written paper~\cite{lu2024ai,
yamada2025ai, tang2025ai, schmidgall2025agent, gottweis2026accelerating, li2026autosota}. Most
of these systems run the same loop: they propose an idea, implement and test it, and refine the
idea or the code from the results. Coding agents now handle the implementation side of this
loop well, so the starting idea increasingly decides both the final outcome and how many
iterations it takes to get there~\cite{liu2026ideascientist}. Ideation, however, remains the
weakest link.

Existing work improves ideation along two lines. Workflow-based systems build an iterative loop
of generation and refinement around the model, in which agents retrieve literature, critique,
debate and revise candidate ideas~\cite{Baek2024ResearchAgentIR, hu2025nova, zhao2025deep,
yu2024researchtown, gottweis2026accelerating, liu2026mindflow}. Training-based methods
fine-tune or reinforce the generator, with rewards from learned reviewers or citation
impact~\cite{weng2025cycleresearcher, tong2026ai}, or with reasoning chains reconstructed from
published papers that lead from a research gap to its idea~\cite{oneill2025sparks,
zhao2026agentic, liu2026ideascientist}.

Both lines tell the model to think, but not how to think. A workflow decides when the model is
called and what it reads, and a training signal supervises the final idea or a chain that jumps
from the gap straight to it; in either case, nothing specifies the moves the reasoning should
make. Inside each call the model reasons step by step, the paradigm behind recent progress in
mathematics and code~\cite{wei2022chain, openai2024o1, guo2025deepseek}. The step earns its
power in those domains from verification: each step can be checked against a derivation or a
test, and reinforcement learning can reward the chains whose answers verify. Ideation offers
neither a checkable step nor a unique answer. A step there is just an undelimited span of text,
so a single step can hide a whole leap of thought, and with no verifier to catch the leap it
blurs into a generic statement. The resulting ideas are vague, or drift toward the nearest idea
already in the literature~\cite{jiang2025artificial, gupta2025glitters, nagarajan2025roll}.
What LLM ideation lacks is an account of how to think: a repertoire of moves that makes each
step a deliberate, checkable act, playing the role the verifiable step plays for mathematics.

Research on creativity points to what those moves are. Scientific creativity is less a matter
of unstructured inspiration than of a small repertoire of thinking methods applied with
discipline: reduction to first principles exposes what a mechanism essentially does,
structure-mapping analogy carries a working mechanism across domains, thought experiments probe
it under idealized conditions, and conceptual change deforms an idea along one
axis~\cite{gentner1983structure, gick1980analogical, brown1991laboratory, thagard1992conceptual}.
In-vivo studies find working scientists making exactly these moves~\cite{dunbar1997scientists},
and accounts of creative thought trace new ideas to such moves joining remote
ideas~\cite{koestler1964act, mednick1962associative, uzzi2013atypical}. The methods are what turn
a leap into reasoning: nothing on the surface of softmax attention and gating suggests joining
them, yet reducing both to first principles shows that each selects which information to keep,
and an analogy then places a gate on attention, which yields gated attention~\cite{qiu2025gated}.
An LLM should therefore not only reason step by step but know which move each step makes, as
\Cref{fig:insight} sketches: typed cognitive operations turn free-form steps into declared,
checkable and trainable acts of thought.

We realize this view as \textbf{CreaThink}, which treats creative thinking as a craft that can be
taught and teaches a language model how to think by making typed cognitive operations the steps
of its own reasoning. Every step
declares one of six operators: three deepen the idea under consideration in place, through
first-principles decomposition, thought experiment and hypothesis deduction, and three move the
reasoning to a new idea, through free association, cross-domain analogy and concept evolution.
Retrieval can be invoked at any step, the reasoning terminates by naming the mechanism it
converged on, and a realization step writes that mechanism into a full five-field proposal.
Teaching a model to think this way requires such trajectories at scale, and here LLM ideation
resists the standard recipe: rejection sampling keeps a rollout only when a verifiable answer
certifies it, and ideation has no such certificate. Oracle-guided synthesis instead gives the
teacher a destination: the teacher reasons from a published paper's research gap toward the
paper's idea, sees that idea only as navigation, under anti-leakage constraints and retrieval
truncated at the publication date, and a filtering cascade removes trajectories that leak the
destination or drift from it. Fine-tuning on the surviving trajectories turns a small open
model into one that thinks with these operations natively.

We evaluate CreaThink on InnoEval and LiveIdeaBench under their official protocols, against four
baselines run on the same backbone~\cite{qiao2026innoeval, ruan2026evaluating,
si2025can, yu2024researchtown, gottweis2026accelerating, tang2025ai}. \textbf{CreaThink} outperforms every
baseline on all five InnoEval dimensions, raising the total by \textbf{8.9\%} and novelty by 6.6\% over
the strongest competitor. On LiveIdeaBench it achieves the best overall score, improves
originality by \textbf{9.2\%}, and leads the strongest baseline in \textbf{18 of the 22} disciplines. Ablations
show that removing either family of thinking operations, or their demonstrations, degrades the
ideas on both benchmarks, most of all their originality, and that reasoning and realization are
complementary. The gains grow with backbone capability,
and the distilled 8B model surpasses every same-backbone baseline by \textbf{18.7\%} and a
purpose-built 30B ideation model by 15.3\%.

Our contributions are threefold.
\vspace{-2mm}
\begin{enumerate}
\setlength{\itemsep}{1pt}
\setlength{\parskip}{0pt}
\setlength{\parsep}{0pt}
    \item We formalize the methods of creative thought as typed cognitive operations, declared,
    auditable and supervisable steps of an LLM's own reasoning, which tell the model how to think
    where ideation offers no verifier for its steps.

    \item We propose CreaThink, which instantiates these operations as six operators with a
    realization step, together with oracle-guided trajectory synthesis, which teaches a model to
    think with them without a verifiable answer.

    \item On two benchmarks spanning 22 disciplines and five backbones, CreaThink outperforms
    all baselines, and its distilled 8B model outperforms every same-backbone baseline.
\end{enumerate}

%% file: 2.Related.tex
\section{Related Work}
\label{sec:related}

\subsection{Automated Research}
\label{sec:rw-autoresearch}

Automated research systems aim to run the full research cycle with language-model agents. The
AI Scientist and its successors generate ideas, write code, run experiments and draft
papers~\cite{lu2024ai, yamada2025ai}, and a growing family of systems extends this loop with
tool use, multi-agent collaboration and long-horizon execution~\cite{schmidgall2025agent,
tang2025ai, zhang2025internagent, jansen2025codescientist, mitchener2025kosmos,
Weng2025DeepScientistAF, gottweis2026accelerating, li2026autosota}, while evolutionary coding
agents pursue the same goal for algorithmic discovery~\cite{RomeraParedes2023MathematicalDF,
Novikov2025AlphaEvolveAC}. In all of these systems ideation is coupled with execution, so the
starting idea bounds what the later stages can achieve and sets how many costly iterations they
need, which is why recent work isolates ideation as a standalone task~\cite{liu2026ideascientist}
and why this paper focuses on it.

\subsection{Research Ideation}
\label{sec:rw-ideation}

Work on ideation itself falls into two lines. Inference-time orchestration arranges an
iterative loop of generation and refinement around a frozen model: retrieval and template
methods ground generation in the literature~\cite{Wang2023SciMONSI, Baek2024ResearchAgentIR,
Wang2024SciPIPAL, li2024chain, yang2024moose, hu2025nova}, concept-network exploration and
multi-agent debate refine candidate ideas~\cite{zhao2025deep, Su2024ManyHA, yu2024researchtown,
gottweis2026accelerating}, and MindFlow and CAR expose named thinking
operations as prompted modules or logged tools around the model~\cite{liu2026mindflow,
yu2026ground}. Post-training methods instead optimize the generator, either against learned
reviewers, citation impact or diversity rewards~\cite{weng2025cycleresearcher, li2024learning,
tong2026ai, kale2026learning, sauter2026evoideator, wadhwa2026training, guo2026infrl}, or on
supervision derived from published papers, such as paper-derived specifications, date-cutoff
agent training, and reasoning distilled into free-form text or steered
trajectories~\cite{fan2026deepinnovator, heyueya2026giants, chen2026ideaanchor,
liu2026ideascientist, oneill2025sparks, gu2026mori, zhao2026agentic}. The first line reproduces
the visible stages of human ideation while each stage still asks the model to think freely, and
the second supervises a direct chain from the gap to the core idea. In neither case are the
moves inside the reasoning specified; CreaThink specifies them, as typed cognitive operations
that the model is trained to perform.

\subsection{Reasoning in Language Models}
\label{sec:rw-reasoning}

Chain-of-thought prompting made the step the unit of language-model
reasoning~\cite{wei2022chain, zhou2023least}, and later work shapes how steps are organized,
through trees and graphs, self-composed or retrieved reasoning structures, and prompts that
elicit abstraction or analogy within a step~\cite{yao2023tree, besta2024graph, zhou2024self,
yang2024buffer, zheng2024take, yasunaga2024large, yu2024thought}. These methods shape the
topology of reasoning but leave each node an arbitrary span of text, and the reinforcement
learning that turned stepwise reasoning into a training signal relies on verifiable answers
that ideation does not have~\cite{openai2024o1, guo2025deepseek}. A second line lifts
reasoning above the token into latent concepts or continuous
thoughts~\cite{barrault2024large, hao2025training, zhang2025soft, qu2025dynamic, iyer2026beyond},
gaining abstraction at the cost of the readable argument a research proposal requires, and
next-token prediction itself limits open-ended creative generation~\cite{nagarajan2025roll}.
Closest in spirit, Universe of Thoughts turns Boden's creativity types into inference-time
operators around the model~\cite{suzuki2025universe, boden2004creative}. CreaThink keeps reasoning
explicit and types every step as a cognitive operation the model is trained to perform, so the
structure lives inside the policy rather than in prompts around it.

%% file: 3.Methods.tex
\section{Method}
\label{sec:method}

\begin{figure*}[t]
    \centering
    \includegraphics[width=\linewidth]{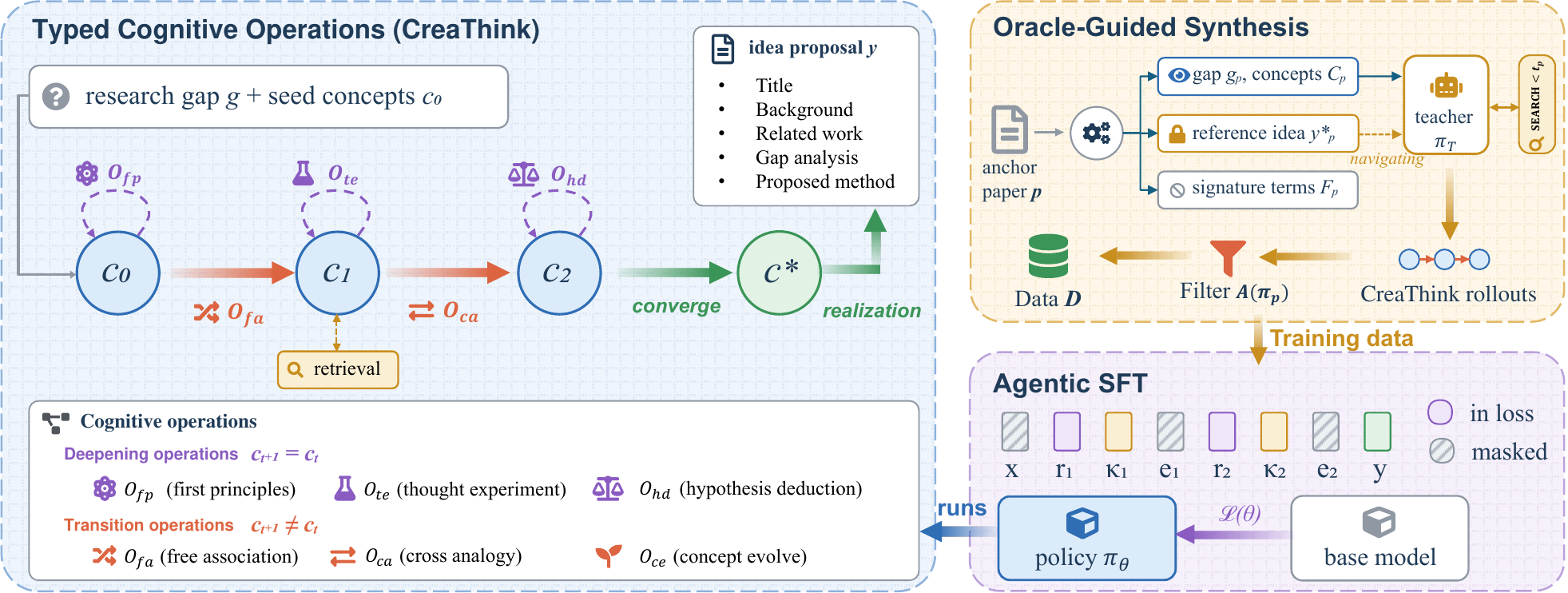}
    \caption{Overview of CreaThink. Left: reasoning with typed cognitive operations. Every step
    declares an operation on the idea in focus: deepening operations analyze it in place,
    transition operations move to a new one, retrieval can be called at any step, and the
    converged mechanism $c^{\ast}$ is realized into a five-field proposal. Right: how the model
    learns to think this way. Oracle-guided synthesis lets a teacher reach a published paper's
    idea from its research gap, seeing the idea only as navigation, and agentic SFT trains the
    policy that performs the operations.}
    \label{fig:overview}
\end{figure*}

CreaThink consists of an inference paradigm and a training recipe, shown in \Cref{fig:overview}.
\Cref{sec:cbc} formalizes reasoning as a policy that chooses a typed cognitive operation at
every step, together with the realization step that turns a converged trace into a proposal.
\Cref{sec:operators} instantiates the operations as six cognitive operators. \Cref{sec:synth}
teaches the model to think with them: oracle-guided synthesis produces trajectories in this form
from published papers, and agentic supervised fine-tuning internalizes them.

\subsection{Reasoning with Typed Cognitive Operations}
\label{sec:cbc}

The input to ideation is $x = (g, C_0, R_0)$, a research gap $g$, a set of seed concepts
$C_0$, and seed references $R_0$, and the output is a proposal $y$ with five fields: title,
background, related work, gap analysis and proposed method. CreaThink models ideation as a sequence
of typed cognitive operations. A cognitive operation needs an object to act on, and a concept is a
natural choice: it is what first-principles decomposition reduces, what an analogy maps and what
an evolution deforms. The reasoning therefore proceeds concept by concept, with deepening
operations working on the concept in focus and transition operations moving to a new one.
Letting $\mathcal{C}$ denote the space of natural-language concept names, the state at step $t$ is
\begin{equation}
s_t = (c_t, h_t), \qquad c_t \in \mathcal{C},
\end{equation}
where $c_t$ is the concept in focus and $h_t$ is the history of reasoning and retrieved
evidence. An action $a_t = (o_t, z_t)$ pairs an operator type $o_t$ with the text $z_t$ that
carries it out. Operator types come from
\begin{equation}
\mathcal{O} \;=\; \mathcal{O}_{\mathrm{deep}} \cup \mathcal{O}_{\mathrm{shift}} \cup
\{\textsc{search}, \textsc{converge}\},
\end{equation}
where deepening operators analyze the current concept and transition operators move to a new
one. The state evolves as
\begin{equation}
c_{t+1} =
\begin{cases}
c_t, & o_t \in \mathcal{O}_{\mathrm{deep}} \cup \{\textsc{search}\},\\
\nu(z_t) \neq c_t, & o_t \in \mathcal{O}_{\mathrm{shift}},
\end{cases}
\label{eq:transition}
\end{equation}
with $h_{t+1} = h_t \oplus (o_t, z_t, e_t)$, where $\nu(z_t)$ is the concept that a transition
introduces and names, and $e_t$ is the retrieval result when $o_t = \textsc{search}$ and empty
otherwise. The policy factorizes into an operator decision and its execution,
\begin{equation}
\pi_\theta(a_t \mid s_t, x) = \pi_\theta(o_t \mid c_t, h_t, x)\,
\pi_\theta(z_t \mid o_t, c_t, h_t, x),
\label{eq:policy}
\end{equation}
and a trajectory $\tau = (s_0, a_0, \dots, s_T, a_T)$ ends with $o_T = \textsc{converge}$, whose
text $z_T$ coins a name $c^{\ast}$ for the converged mechanism and compares it with two or
three alternatives. A trajectory is thus a sequence of declared operations, each grounded in
the idea it acts on. Compared with step-level chain-of-thought, the first factor of
\Cref{eq:policy} is what CreaThink adds: every step declares which cognitive operation it performs,
and this choice of how to think is exactly what training supervises. \Cref{sec:operators}
instantiates the two operation families.

A converged trace records which mechanism was reached and why, in the compressed register of
reasoning, whereas a reader needs the mechanism formalized, positioned against prior work and
paired with a design that could test it. A realization step therefore writes the proposal
conditioned on the trace,
\begin{equation}
y \sim p_\theta\big(y \mid \tau, D_\tau, x\big), \qquad D_\tau = R_0 \cup \textstyle\bigcup_t e_t,
\label{eq:realize}
\end{equation}
with $c^{\ast}$ fixed as the contribution. It formalizes the mechanism, contrasts it with
specific prior work in $D_\tau$, states its assumptions, and specifies benchmarks, baselines,
ablations and the predictions that would refute it. Realization runs on the same model and may
change how the idea is presented but not what the idea is.

\subsection{Cognitive Operators}
\label{sec:operators}

\begin{figure}[t]
    \centering
    \includegraphics[width=\linewidth]{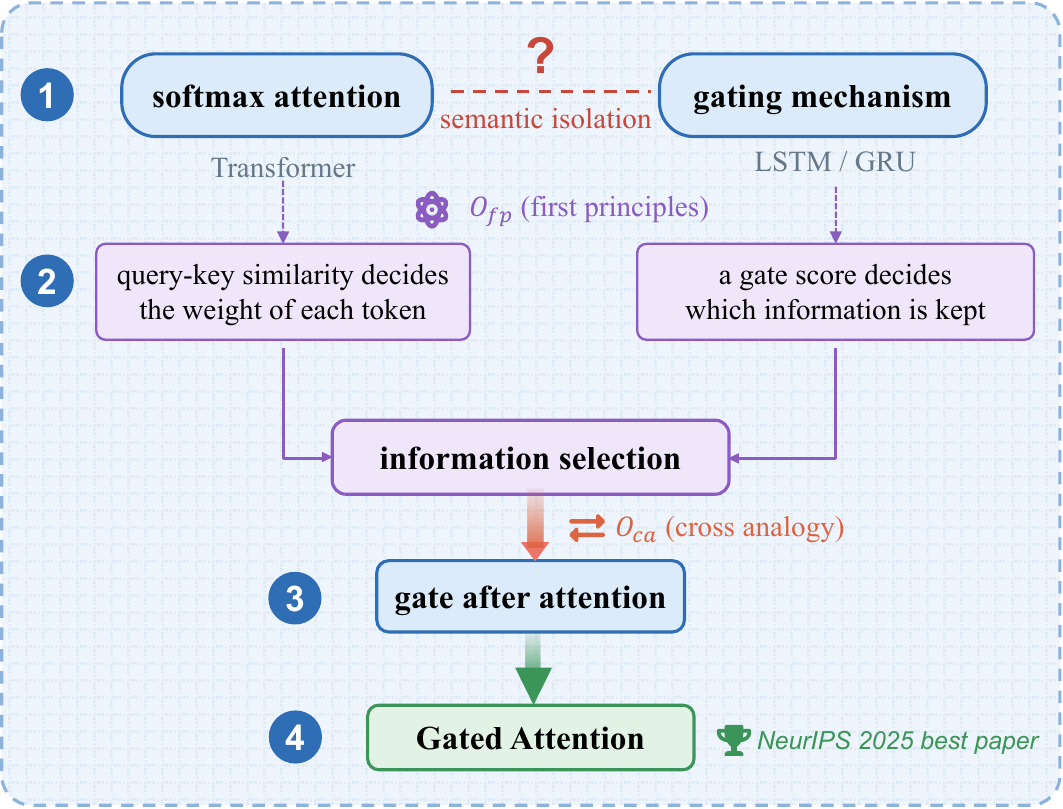}
    \caption{A CreaThink trajectory that reaches gated attention~\cite{qiu2025gated}. The two seed
    concepts look unrelated until first-principles decomposition reduces both to information
    selection, after which a transition combines them and convergence names the mechanism.}
    \label{fig:example}
\end{figure}

The operator set $\mathcal{O}_{\mathrm{deep}} \cup \mathcal{O}_{\mathrm{shift}}$ formalizes
six methods of creative thought, illustrated in \Cref{fig:overview}. Each operator is a declared move with a defined effect on the state, so a trace can be audited move by move: one can ask which concept was in focus, which operator moved the reasoning, and whether the move is warranted by the text that carries it.
\begin{itemize}[leftmargin=*,itemsep=1pt,topsep=2pt,parsep=0pt]
    \item \textsc{First Principles} $O_{\mathrm{fp}}$ strips the domain-specific assumptions
    from $c_t$ and restates it in mathematical, physical or information-theoretic terms, which
    separates its essential properties from historical ones.
    \item \textsc{Thought Experiment} $O_{\mathrm{te}}$ runs the mechanism under idealized or
    extreme conditions, such as unbounded capacity or an adversarial intervention, and observes
    what survives.
    \item \textsc{Hypothesis Deduction} $O_{\mathrm{hd}}$ states a falsifiable claim about
    $c_t$, derives its observable consequences, and attempts to refute it.
    \item \textsc{Free Association} $O_{\mathrm{fa}}$ leaves the current domain for a
    structurally isomorphic concept elsewhere.
    \item \textsc{Cross Analogy} $O_{\mathrm{ca}}$ maps the working mechanism of a mature field
    onto the present problem, carrying its relational structure rather than surface
    features~\cite{gentner1983structure}.
    \item \textsc{Concept Evolve} $O_{\mathrm{ce}}$ deforms $c_t$ within its family along one
    declared axis, namely granularity, scope, position, constraint or duality, as in moving from
    next-token to next-scale prediction or from single-turn to multi-turn reward.
\end{itemize}
The first three form $\mathcal{O}_{\mathrm{deep}}$ and the last three
$\mathcal{O}_{\mathrm{shift}}$. Combining two concepts is not a separate operator. It is a
transition whose new concept contains both, usually prepared by deepening steps that make the
two comparable. \Cref{fig:example} traces a complete trajectory of this kind: first-principles
decomposition reveals that softmax attention and gating both perform information selection, and
a transition then places a gate on the attention output. In text, a trajectory is a tagged
sequence inside a \texttt{<think>} block, with one tag for the concept in focus, one per
operator, one for retrieval and one for convergence; \Cref{sec:format} gives an example.

CreaThink deliberately does not script when each operator fires. A trajectory is well formed if it
opens by anchoring a seed concept, applies operators whose declared type matches what their
text actually does, lets every transition introduce an anchor that subsequent steps use, and
terminates with a named convergence. Within this grammar, the choices that matter are left to
the policy: whether the current concept is exhausted, whether to move near or far, and when the
accumulated structure licenses convergence. These choices are exactly the first factor of
\Cref{eq:policy}, and they are what the synthesized trajectories of \Cref{sec:synth} supervise.
In this respect CreaThink differs in kind from workflow systems that call creative operations as
external modules: here the operators are the steps of the model's own reasoning, and the
structure lives inside the policy rather than in a loop around it.

\begin{table*}[t]
\centering
\caption{Main comparison on the GLM-5.3 backbone under the official protocols, judged by
GLM-5.3. InnoEval reports the five official dimensions and their mean over the 47
questions for which every method produced a valid proposal; LiveIdeaBench reports its three
official dimensions and their mean over all 220 keywords. \textbf{Bold} is best, \underline{underlined}
second best. $^{\star}$ marks a margin over the nearest baseline that is significant at 95\% by
a paired test. \Cref{tab:opus} repeats the comparison with Claude Opus 5.5 as judge.}
\label{tab:main}
\small
\setlength{\tabcolsep}{3.6pt}
\begin{tabular}{@{}lcccccc|cccc@{}}
\toprule
& \multicolumn{6}{c|}{\textbf{InnoEval} (5-persona panel)} & \multicolumn{4}{c}{\textbf{LiveIdeaBench} (22 disciplines)} \\
\cmidrule(lr){2-7}\cmidrule(lr){8-11}
\textbf{Method} & Clar. & Nov. & Val. & Feas. & Sig. & Total & Orig. & Feas. & Clar. & Total \\
\midrule
Si et al.~\cite{si2025can}                   & 6.75 & 5.34 & 5.29 & 5.37 & 6.02 & 5.75 & 5.97 & 4.85 & 7.92 & 6.25 \\
ResearchTown~\cite{yu2024researchtown}       & \underline{7.47} & \underline{5.62} & \underline{5.66} & 5.76 & \underline{6.38} & \underline{6.18} & 5.44 & 4.68 & 7.39 & 5.84 \\
Co-Scientist~\cite{gottweis2026accelerating} & 6.51 & 5.16 & 5.54 & \underline{6.09} & 5.80 & 5.82 & \underline{6.32} & 4.60 & 7.91 & 6.27 \\
AI-Researcher~\cite{tang2025ai}              & 7.20 & 5.41 & 5.66 & 5.69 & 6.24 & 6.04 & 6.23 & \textbf{5.69} & \underline{8.02} & \underline{6.65} \\
\midrule
\textbf{CreaThink (ours)} & \textbf{7.97}$^{\star}$ & \textbf{6.00}$^{\star}$ & \textbf{6.23}$^{\star}$ & \textbf{6.85}$^{\star}$ & \textbf{6.59}$^{\star}$ & \textbf{6.73}$^{\star}$ & \textbf{6.90}$^{\star}$ & \underline{5.55} & \textbf{8.16}$^{\star}$ & \textbf{6.87}$^{\star}$ \\
\bottomrule
\end{tabular}
\end{table*}

\subsection{Learning to Think with Operators}
\label{sec:synth}

Training the policy in \Cref{eq:policy} requires trajectories in CreaThink form. Agentic data
synthesis usually relies on rejection sampling, which keeps a teacher rollout
$\tau \sim \pi_T(\cdot \mid x)$ only when its answer is verified~\cite{Li2025WebSailorNS,
Tao2025WebShaperAD}. Ideation offers no verifier, and in an open answer space an unguided
rollout rarely reaches an idea worth keeping. We therefore turn the undirected search into a
directed reconstruction by giving the teacher a destination.

For each anchor paper $p$ with publication date $t_p$, an extractor $E$ produces
\begin{equation}
E(p) = \big(g_p,\; C_p,\; y^{\ast}_p,\; F_p\big),
\end{equation}
where $g_p$ is the research gap stated without reference to the paper's method, $C_p$ are two
to four pre-existing concepts related to the gap, $y^{\ast}_p$ is the paper's contribution in
the five-field format, and $F_p$ is the set of the paper's signature terms. The student input is
$x_p = (g_p, C_p, R_p)$ with seed references $R_p$, so nothing in it reveals $y^{\ast}_p$. The
teacher additionally conditions on the reference idea and retrieves only from work published
before $t_p$:
\begin{equation}
\tau_p \sim \pi_T\big(\cdot \mid x_p,\, y^{\ast}_p\big), \qquad
e_t \in \textsc{Search}_{<t_p}(z_t).
\end{equation}
The reference idea may influence where the trajectory goes, that is, which operators the
teacher selects, but not how each step is justified: every step text $z_t$ must follow from
$(c_t, h_t, x_p)$ alone. A set of constraints $\Phi$ in the teacher prompt enforces this. It
forbids hindsight phrasing, requires each operator to be entailed by the preceding text,
derives retrieval queries from the current state, ties every retrieval to a stated question and
to what the result changed, and presents the final naming as a comparison among alternatives.

A rollout is kept only if it satisfies the constraints, keeps the paper's signature terms out
of its queries, and reconstructs the reference idea:
\begin{equation}
\begin{aligned}
A(\tau_p) = {}& \mathbb{I}\big[\tau_p \models \Phi\big]\,
\mathbb{I}\big[F_p \cap Q(\tau_p) = \emptyset\big]\\
&\cdot \mathbb{I}\big[\mathrm{sim}(y_{\tau_p}, y^{\ast}_p) \geq \delta\big],
\end{aligned}
\end{equation}
where $Q(\tau_p)$ is the set of retrieval queries and $y_{\tau_p}$ is the proposal the rollout
ends with. The training set is $\mathcal{D} = \{(x_p, \tau_p) : A(\tau_p) = 1\}$. Because $x_p$
never contains $y^{\ast}_p$, the training input matches the deployment input exactly. The
reference idea shapes the destination of each trajectory, the constraints shape its form, and
only the form is what the student learns. \Cref{sec:impl} lists the full filtering rules and
\Cref{sec:leakage-app} audits residual leakage.

\textbf{Agentic supervised fine-tuning.}
Each trajectory is linearized into a multi-turn interaction
$H = (x, a_1, e_1, \dots, a_{n-1}, e_{n-1}, a_n)$. The prompt $x$ carries the operator
specification, the tool schema and the input; each assistant turn $a_t = (r_t, \kappa_t)$
consists of operator-tagged reasoning tokens $r_t$ and an optional tool call $\kappa_t$; and
$e_t$ is the tool response, with the final turn emitting the proposal. Following agentic
fine-tuning practice~\cite{Chen2023FireActTL, Fang2025TowardsGA}, we optimize only the tokens the
model itself generates. Let $\mathcal{T}$ be the set of tokens in all $r_t$ and $\kappa_t$. Given
the model $\pi_\theta$, the loss is
\begin{equation}
\mathcal{L}(\theta) = -\frac{1}{|\mathcal{T}|}
\sum_{k=1}^{|H|} \mathbb{I}[x_k \in \mathcal{T}] \, \log \pi_\theta\big(x_k \mid x_{<k}\big),
\end{equation}
where $x_k$ is the $k$-th token of $H$ and $\mathbb{I}[\cdot]$ is the indicator function. Prompt tokens and tool responses stay visible in the
context $x_{<k}$ but receive no gradient. The model therefore conditions on retrieved evidence
without learning to reproduce it, and gradients flow only through its own decisions: which
concept to anchor, which operator to apply, when to retrieve, and when to converge.
Hyperparameters are listed in \Cref{sec:impl}.

%% file: 4.Experiments.tex
\section{Experiments}
\label{sec:exp}

\subsection{Setup}
\label{sec:setup}

\textbf{Benchmarks and judging.}
We evaluate on InnoEval~\cite{qiao2026innoeval} and LiveIdeaBench~\cite{ruan2026evaluating}
under their official scoring protocols. InnoEval scores a full proposal on clarity, novelty,
validity, feasibility and significance from the viewpoint of a panel of reviewer personas; we
use a stratified sample of 50 research questions. LiveIdeaBench scores a short idea generated
from a single scientific keyword on originality, feasibility and clarity; we use 220 keywords
covering all 22 disciplines. GLM-5.3 at temperature 0 judges every method on both benchmarks.
It is also the backbone of every method in the main comparison, so any preference for its own
text applies to all methods alike, and \Cref{sec:judges} repeats the comparison with Claude Opus
5.5 from a different model family. Generations that fail to produce an idea are handled
identically for every method, as described in \Cref{sec:eval}.

\textbf{Baselines.}
We compare against four published systems: the over-generate-and-rank pipeline of Si et
al.~\cite{si2025can}, the research-community simulation ResearchTown~\cite{yu2024researchtown},
the multi-agent Co-Scientist~\cite{gottweis2026accelerating}, and the end-to-end research agent
AI-Researcher~\cite{tang2025ai}. Every baseline is re-run on the same backbone as our method,
and a shared reformatting step maps all outputs to the same five-field schema, so differences
reflect the method alone. Direct prompting of the same backbone appears as a control in the ablation study.

\textbf{Models.}
The main experiments use GLM-5.3 as the backbone. The scaling analysis spans five backbones of
the same family, GLM-5, GLM-5.1, GLM-5.2, GLM-5.3-Flash and GLM-5.3. For distillation, anchor
papers come from AMiner, filtered by citation count and CCF venue to 175{,}785 parsed papers,
from which oracle-guided synthesis with a GLM-5.1 teacher yields 161{,}047 trajectories; we
fine-tune Qwen3-8B on them, and all baselines in that comparison run on the same Qwen3-8B.
\Cref{sec:corpus} details the corpus and training setup.

\subsection{Main Results}
\label{sec:main}

\Cref{tab:main} shows that CreaThink outperforms every baseline on all five InnoEval dimensions, each
margin significant, and raises the total by 8.9\% over the strongest competitor. The four
baselines differ from one another by only about 7\% in total, so a structural change
in how the idea is reasoned out moves quality further than the choice among existing workflows.
The gains are largest on feasibility and validity, 12.5\% and 10.1\%, which shows that the
novelty gained by moving between concepts is not bought at the expense of rigor: the mechanism
is fixed before the proposal is written, and realization spends its effort making that mechanism
precise and testable.

On LiveIdeaBench CreaThink achieves the best total and its largest gain on originality, 9.2\% above
the nearest baseline, while also leading clarity. The benchmark asks for a hundred-word idea
from a single keyword, so this setting isolates the reasoning trace from proposal writing, and the
originality gain is the direct effect of reasoning with typed operations. On feasibility CreaThink is within
2.5\% of AI-Researcher, a difference that is not significant. \Cref{sec:feas} shows that it
arises because AI-Researcher recasts many keywords as machine-learning studies, and that on
keywords where both methods stay within the keyword's own field the two are level.

\begin{figure}[t]
    \centering
    \includegraphics[width=\columnwidth]{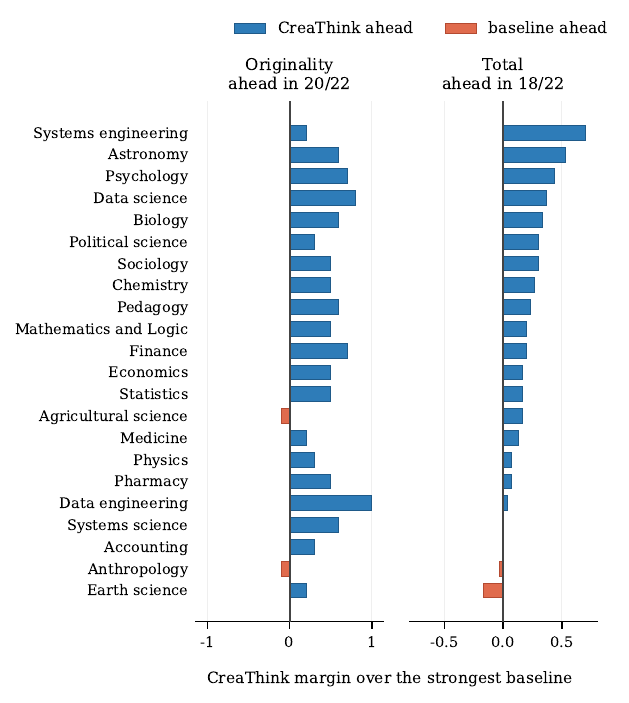}
    \caption{LiveIdeaBench by discipline, judged by GLM-5.3, ten keywords per discipline. Each
    bar is CreaThink's margin over the strongest of the four baselines in that discipline and on that
    dimension, so the comparison point can be a different system in every row. Disciplines are
    ordered by the margin on the total; \Cref{fig:discipline-full} shows all four dimensions.}
    \label{fig:discipline}
\end{figure}

\Cref{fig:discipline} compares CreaThink in each discipline with the strongest of the four baselines
there, a stricter test than comparing with any single system. CreaThink leads originality in 20 of the
22 disciplines and the total in 18, across the natural sciences, the social sciences and
engineering alike, so the advantage is not concentrated in a few fields close to the training
data. \Cref{fig:discipline-full} in the appendix repeats the comparison on all four dimensions.

The judged novelty is corroborated by a prior-art check. For every generated idea we extract
its core claim, retrieve candidate prior work from Semantic Scholar through three
differently-phrased queries, and let a judge decide per paper whether the same mechanism has
already been proposed (\Cref{sec:priorart}). Only 4.5\% of CreaThink's LiveIdeaBench ideas and
6.0\% of its InnoEval proposals are anticipated by a retrieved paper, about half the rate of
the strongest baseline on each benchmark, and the share of ideas with no mechanism-level
overlap at all is also the highest of all methods.

\subsection{Human Evaluation}
\label{sec:human}

\begin{table}[t]
\centering
\caption{Human evaluation on the 47 InnoEval questions of \Cref{tab:main}, all drawn from AI
research. Each proposal is rated by three of 19 AI researchers on a 1--10 scale, with system
identities hidden (\Cref{sec:humaneval}). Scores are averaged over raters, then questions;
Overall is a separate holistic score, not the mean of the five dimensions. \textbf{Bold} is
best, \underline{underlined} second best.}
\label{tab:human}
\footnotesize
\setlength{\tabcolsep}{3pt}
\resizebox{\columnwidth}{!}{%
\begin{tabular}{@{}lcccccc@{}}
\toprule
\textbf{Method} & Clar. & Nov. & Val. & Feas. & Sig. & Overall \\
\midrule
ResearchTown~\cite{yu2024researchtown} & \underline{6.32} & 6.16 & 6.29 & \underline{6.33} & \underline{5.98} & 6.17 \\
AI-Researcher~\cite{tang2025ai}        & 6.14 & \underline{6.38} & \underline{6.45} & 6.29 & 5.74 & \underline{6.25} \\
\midrule
\textbf{CreaThink (ours)}              & \textbf{6.83} & \textbf{6.87} & \textbf{7.02} & \textbf{6.95} & \textbf{6.39} & \textbf{6.94} \\
\bottomrule
\end{tabular}}
\end{table}

The human study covers InnoEval, whose research questions all come from
machine-learning papers and so fall within the raters' expertise; LiveIdeaBench spans 22
disciplines that no single pool of raters can cover. We compare CreaThink with the two strongest
baselines of \Cref{tab:main}, ResearchTown and AI-Researcher, on all 47 questions of the main
comparison. Nineteen raters, each holding or pursuing a PhD in AI with at least one
first-author paper at a major AI venue, read the three proposals for a question side by side,
in the shared five-field format of the main comparison, with system identities hidden and the
order randomized per rater. Each question is rated by three raters, 423 proposal ratings in
total, on the five InnoEval dimensions and an overall score. \Cref{sec:humaneval} gives the
rater instructions verbatim, together with the assignment procedure.

\Cref{tab:human} shows that human experts confirm the automatic results. CreaThink receives the
highest score on all five dimensions and an overall score of 6.94, 11.0\% above AI-Researcher,
while the two baselines are within 0.08 of each other. As under GLM-5.3, the largest
dimension margins are on feasibility and validity, 9.8\% and 8.8\% over the nearest baseline,
so the experts reward the same property the judge does: a mechanism that is fixed precisely
enough to be tested, rather than novelty alone. The overall margin exceeds the margin on every
single dimension, so the experts' holistic preference for CreaThink is stronger than any one
criterion conveys. The margins are of the same order as the judge's in \Cref{tab:main}, 8.9\%
in total, which supports relying on GLM-5.3 for the remaining experiments.

\begin{figure*}[t]
    \centering
    \includegraphics[width=\linewidth]{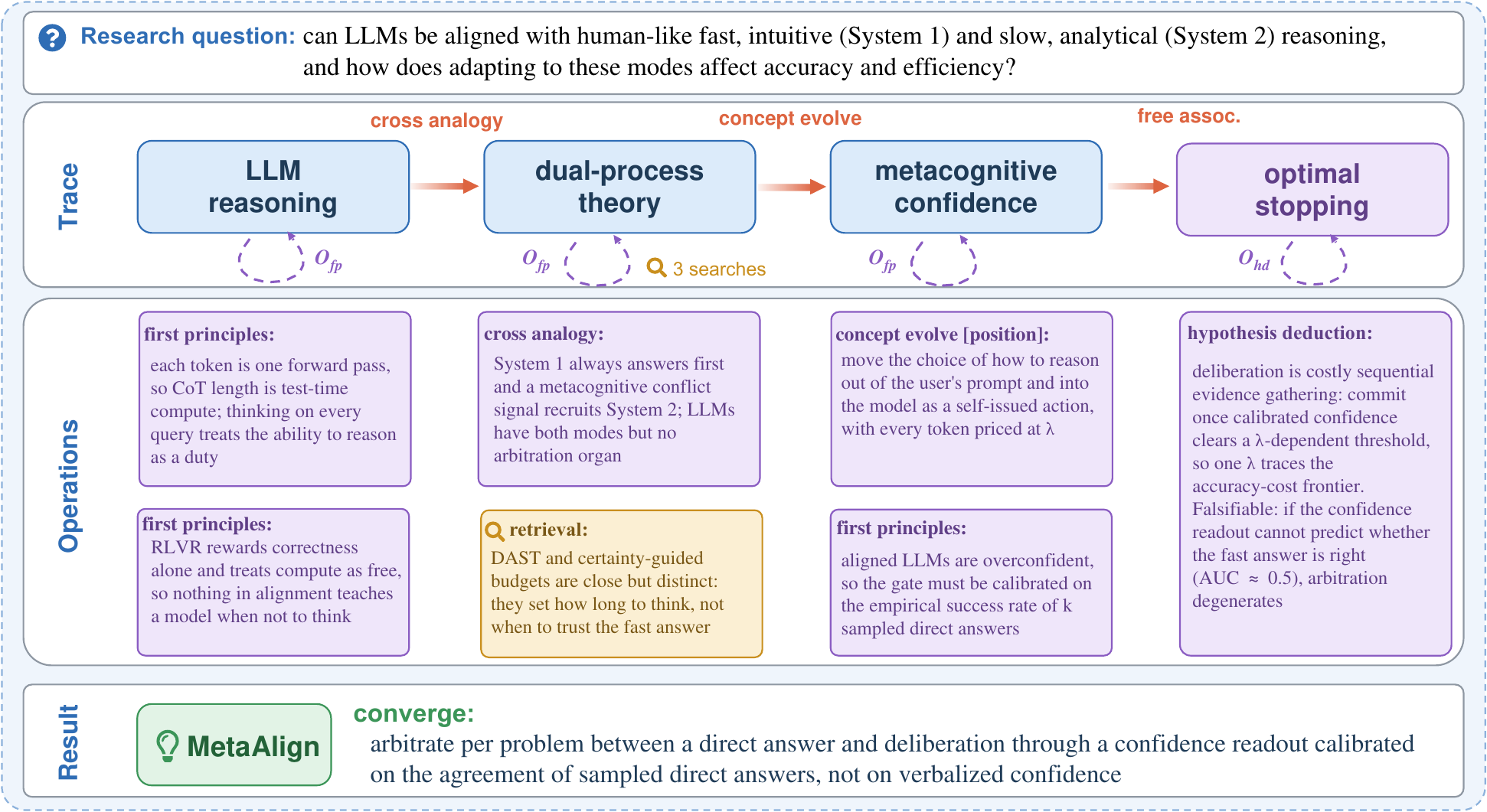}
    \caption{A complete CreaThink trajectory on an InnoEval test question, GLM-5.3 backbone,
    condensed from the original trace. Each card summarizes one operator application; arrows
    are the typed transitions. The trace converges on MetaAlign, which arbitrates between
    intuition and deliberation through a confidence readout calibrated on empirical agreement;
    \Cref{fig:metaalign} executes it.}
    \label{fig:case}
\end{figure*}

\begin{figure}[t]
    \centering
    \includegraphics[width=\columnwidth]{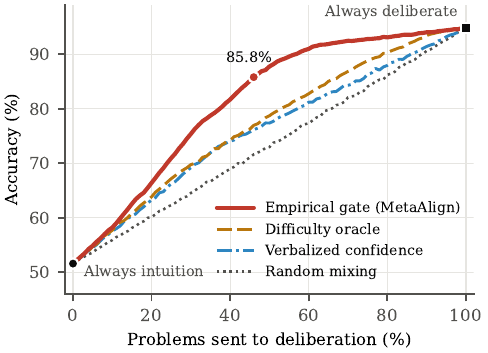}
    \caption{Executing MetaAlign on MATH-500 with GLM-5.2. Each curve sweeps the share of
    problems sent to deliberation, upgrading first those its signal trusts least, so random
    mixing is the straight no-information diagonal and any curve above it is selecting the
    problems worth thinking about. The empirical gate is the proposal's mechanism and the marked
    point is the 46\% operating point discussed in the text; \Cref{tab:metaalign} gives the
    token cost of each policy.}
    \label{fig:metaalign}
\end{figure}

\subsection{Ablation Study}
\label{sec:ablation}

\begin{table}[t]
\centering
\caption{Ablation of CreaThink. The deepening and transition ablations remove the corresponding
operator family from both the instructions and the in-context demonstrations; w/o
demonstrations removes the demonstrations entirely; Full CreaThink is the complete method.}
\label{tab:ablation}
\footnotesize
\setlength{\tabcolsep}{3pt}
\resizebox{\columnwidth}{!}{%
\begin{tabular}{@{}lcccccc@{}}
\toprule
\multicolumn{7}{@{}l}{\textbf{InnoEval}} \\
\textbf{Variant} & Clar. & Nov. & Val. & Feas. & Sig. & Total \\
\midrule
w/o deepening ops.    & 7.87 & 6.16 & 6.18 & 6.74 & 6.68 & 6.73 \\
w/o transition ops.   & 7.85 & 6.18 & 6.22 & 6.70 & 6.77 & 6.74 \\
w/o demonstrations    & 7.74 & 6.29 & 6.11 & 6.60 & 6.75 & 6.70 \\
Full CreaThink              & \textbf{7.95} & \textbf{6.29} & \textbf{6.32} & \textbf{6.91} & \textbf{6.81} & \textbf{6.86} \\
\midrule
\multicolumn{7}{@{}l}{\textbf{LiveIdeaBench}} \\
\textbf{Variant} & & Orig. & Feas. & Clar. & & Total \\
\midrule
w/o deepening ops.    & & 6.71 & 5.47 & 8.05 & & 6.74 \\
w/o transition ops.   & & 6.69 & 5.68 & 8.15 & & 6.84 \\
w/o demonstrations    & & 6.74 & 5.34 & 8.16 & & 6.75 \\
Full CreaThink              & & \textbf{6.95} & \textbf{5.72} & \textbf{8.29} & & \textbf{6.98} \\
\bottomrule
\end{tabular}}
\end{table}

\Cref{tab:ablation} ablates CreaThink on both benchmarks. The two inference stages are complementary
on InnoEval: the reasoning trace alone stays level with direct prompting on the total, 6.22
against 6.26, because it writes the proposal in the compressed register of a reasoning trace,
and the realization stage on top of the same traces reaches 6.83, a gain of 9.8\%. The operator
ablations are strict: each family is removed from the instructions, and the in-context
demonstrations are rewritten so the corresponding moves are not exhibited anywhere in the
prompt. Forbidding the deepening moves costs 1.9\% of the InnoEval total and 3.4\% on
LiveIdeaBench, since concepts that are never decomposed are combined on surface features.
Forbidding the transition moves costs 2.1\% on LiveIdeaBench, whose hundred-word format leaves
no realization stage to compensate. Removing the demonstrations entirely costs 2.3\% and 3.4\%.
The damage concentrates exactly where ideation lives: originality falls significantly in every
LiveIdeaBench ablation, by 0.21 to 0.26 points, so what the thinking operations buy is precisely
the dimension the task exists for. The declared moves are also what keeps a trace auditable, as
\Cref{sec:case} illustrates, and they are the supervision targets that synthesis
(\Cref{sec:synth}) and distillation (\Cref{sec:distill}) build on.

\subsection{Case Study}
\label{sec:case}

\begin{table*}[t]
\centering
\caption{CreaThink on five backbones of one family, every dimension, judged by GLM-5.3. On InnoEval
these runs use the reasoning stage alone, which is the configuration we ran at every
scale; the full method, which adds realization, reaches 6.73 on GLM-5.3 (\Cref{tab:main}). On
LiveIdeaBench they use the first version of the compact-idea prompt, which was run at every
scale and differs from the one in \Cref{tab:main}.}
\label{tab:scaling}
\small
\setlength{\tabcolsep}{4pt}
\begin{tabular}{@{}lcccccc|cccc@{}}
\toprule
& \multicolumn{6}{c|}{\textbf{InnoEval} (5-persona panel)} & \multicolumn{4}{c}{\textbf{LiveIdeaBench} (22 disciplines)} \\
\cmidrule(lr){2-7}\cmidrule(lr){8-11}
\textbf{Backbone} & Clar. & Nov. & Val. & Feas. & Sig. & Total & Orig. & Feas. & Clar. & Total \\
\midrule
GLM-5          & 7.15 & 5.32 & 5.12 & 5.44 & 5.85 & 5.78 & 5.94 & 4.42 & 7.65 & 6.01 \\
GLM-5.1        & 7.19 & 5.43 & 5.11 & 5.40 & 5.91 & 5.81 & 6.08 & 4.21 & 7.49 & 5.92 \\
GLM-5.2        & 7.06 & 5.44 & 5.20 & 5.52 & 5.90 & 5.82 & 6.04 & 4.52 & 7.71 & 6.09 \\
GLM-5.3-Flash  & 7.03 & 5.95 & 5.51 & 5.74 & 6.41 & 6.13 & 6.27 & 4.84 & 7.74 & 6.28 \\
GLM-5.3        & 7.17 & 6.00 & 5.63 & 5.88 & 6.45 & 6.22 & 6.74 & 5.13 & 8.15 & 6.67 \\
\bottomrule
\end{tabular}
\end{table*}

\Cref{fig:case} shows one test trajectory, read along its top row from left to right. The
question asks whether language models can be aligned with fast, intuitive and slow, analytical
reasoning, and what adapting to these modes does to accuracy and efficiency. The model starts
from LLM reasoning and applies first principles: every generated token is one forward pass, so
the length of a chain of thought is test-time compute, and thinking on every query treats the
ability to reason as a duty; alignment that rewards correctness alone never teaches a model
when not to think. A cross analogy to dual-process theory names what is missing: in human
cognition System 1 answers first and a metacognitive conflict signal decides when to recruit
System 2, whereas a language model has both modes but no arbiter. Three searches find adaptive
thinking budgets that set how long to think but not when to trust the fast answer. A concept
evolution then moves the choice of how to reason from the user's prompt into the model, as a
self-issued action with every token priced, and a first-principles step on metacognitive
confidence fixes the crux of the design: because aligned models are overconfident, the arbiter
must be calibrated on the empirical success rate of sampled direct answers, not on what the
model says about itself. A free association to optimal stopping casts deliberation as costly
evidence gathering that ends once calibrated confidence clears a cost-dependent threshold, and
the closing hypothesis deduction states how the idea could fail: if the readout cannot predict
whether the fast answer is right, arbitration degenerates. The trace converges on MetaAlign.
Every step is a single declared operation that can be checked on its own, and the step that
carries the design, empirical rather than verbalized confidence, is one that can be tested.

\textbf{From proposal to practice.} A proposal can read well and still not work, so we executed
the one in \Cref{fig:case}. We instantiated MetaAlign training-free on MATH-500 with GLM-5.2:
intuition is a direct answer (14 tokens, 51.6\% accuracy), deliberation is the thinking mode
(2{,}751 tokens, 94.8\%), and the confidence readout is the agreement among four sampled
direct answers, the empirical label the proposal prescribes (\Cref{sec:execution}). Both
testable claims held. The empirical readout predicts whether the direct answer is right
(AUROC 0.877) while verbalized confidence barely does (0.679), as the model claims at least
95\% certainty on 96\% of problems; the failure condition named in the trajectory therefore
does not occur. Gating on the readout also beats every blind policy at every deliberation rate
(\Cref{fig:metaalign}):
deliberating on the 46\% least-confident problems reaches 85.8\% accuracy, 14.3 points above
random mixing and 8.8 above routing by the benchmark's ground-truth difficulty labels, and
reaching 90\% costs 8\% fewer tokens than random mixing and 12\% fewer than the difficulty
oracle.

\subsection{Scaling Across Backbones}
\label{sec:scaling}

\Cref{tab:scaling} shows that CreaThink improves steadily with backbone capability. From GLM-5 to
GLM-5.3 the InnoEval total of the reasoning stage rises by 7.6\% and novelty by 12.8\%, and on
LiveIdeaBench the total rises by 11.0\%, with originality up 13.5\% and feasibility up 16.1\%.
The gains are not uniform along the ladder: the largest single step falls between GLM-5.2 and
GLM-5.3-Flash, where novelty jumps from 5.44 to 5.95, which suggests the operators begin to pay
off fully once the backbone can sustain the abstraction they call for, reducing a concept to
its essentials or carrying a structure across domains. Notably, the same prompt and operator
set serve all five backbones without any per-model tuning, so the paradigm transfers across
scales as written. The operators therefore draw more from a stronger backbone rather than
saturating, which is what one would expect if they structure the reasoning the backbone
performs instead of substituting for it. Clarity on InnoEval is the one flat dimension across
scales, consistent with the ablation: it is the dimension a raw reasoning trace serves least and
the one the realization stage is there to supply.

\subsection{Distilling CreaThink into a Small Model}
\label{sec:distill}

\begin{table}[t]
\centering
\caption{Distilled 8B model on InnoEval under the official panel, judged by GLM-5.3, on the 78
questions for which every system produced a valid proposal. All pipeline baselines run on the
same Qwen3-8B backbone; SciThinker is a purpose-built 30B ideation model. \textbf{Bold} is best,
\underline{underlined} second best; every CreaThink-8B margin over the nearest system is significant
at 95\% by a paired test.}
\label{tab:distill}
\footnotesize
\setlength{\tabcolsep}{3pt}
\resizebox{\columnwidth}{!}{%
\begin{tabular}{@{}llcccccc@{}}
\toprule
\textbf{Method} & \textbf{Backbone} & Clar. & Nov. & Val. & Feas. & Sig. & Total \\
\midrule
Si et al.      & Qwen3-8B & 5.82 & 4.46 & 4.17 & 4.51 & 4.86 & 4.76 \\
Co-Scientist   & Qwen3-8B & 6.00 & 4.42 & 4.30 & 4.71 & 4.99 & 4.89 \\
AI-Researcher  & Qwen3-8B & 6.21 & 4.51 & 4.30 & 4.66 & 5.15 & 4.96 \\
ResearchTown   & Qwen3-8B & 6.20 & 4.57 & \underline{4.42} & \underline{4.77} & 5.20 & 5.03 \\
SciThinker~\cite{tong2026ai} & Qwen3-30B & \underline{6.49} & \underline{4.79} & 4.34 & 4.69 & \underline{5.59} & \underline{5.18} \\
\midrule
\textbf{CreaThink-8B (ours)} & Qwen3-8B & \textbf{7.50} & \textbf{5.31} & \textbf{5.19} & \textbf{5.91} & \textbf{5.93} & \textbf{5.97} \\
\bottomrule
\end{tabular}}
\end{table}

\Cref{tab:distill} asks whether the paradigm survives distillation into a small open model.
CreaThink-8B, a Qwen3-8B fine-tuned on the 161k synthesized trajectories, outperforms every pipeline
baseline on the same backbone by 18.7\% in total and on every single dimension, and also
surpasses SciThinker, a purpose-built 30B ideation model, by 15.3\% with under a third of its
parameters. The contrast with the workflow baselines is instructive. The same pipelines that
are competitive around a frontier backbone degrade sharply when the backbone shrinks, with the
best of them reaching 5.03: a workflow can only orchestrate the reasoning its backbone already
has, whereas the structure CreaThink internalizes into the parameters survives the change of scale.
The largest margins are on feasibility, 23.9\% over the nearest system, and clarity, 15.6\%,
which indicates that the synthesized trajectories teach not only which thinking moves to make
but also how to write the destination down as a workable proposal. The two stages remain
complementary after distillation: without the realization stage the same model scores 5.44 in
total against 5.99 for the full method, mirroring the stage gap of \Cref{sec:ablation}.
Typed thinking operations therefore help a frontier backbone, and the same operations,
synthesized at scale, transfers to a model that is far cheaper to run and fully open.

%% file: 5.Conclusion.tex
\section{Conclusion}

We argued that LLM ideation needs not only to think but to know how to think, and proposed
CreaThink, which turns the methods of creative thought into typed cognitive operations of the model's
own reasoning, together with oracle-guided synthesis that teaches a model to think with them
from published papers. CreaThink outperforms all baselines on both benchmarks,
improves with backbone capability, and distills into an 8B model
that surpasses every same-backbone baseline. Validating with human experts and extending
synthesis beyond computer science are the next steps.

%% file: 6.appendix.tex
\section{Implementation Details}
\label{sec:impl}

\subsection{Trajectory Synthesis}
\label{sec:corpus}

\textbf{Corpus construction.} Anchor papers come from AMiner. We first collect the 10{,}000
largest computer-science venues on the platform, then crawl each venue's papers in descending
citation order, keeping papers with more than 10 citations and an available PDF, which gives
1{,}980{,}107 unique papers. We then keep papers with $1995 < \text{year} \leq 2026$ whose venue
abbreviation appears in the CCF list of rank A, B and C conferences and journals (681 venues),
leaving 185{,}868 papers. PDFs are downloaded and parsed with GROBID; about ten thousand papers
are dropped for download or parsing failures, giving 175{,}785 parsed papers with title,
abstract and introduction. \Cref{tab:venues} summarizes the venue composition.

\textbf{Extraction and teacher rollout.} For each parsed paper, GLM-5.1 reads the title,
abstract and introduction and emits the research gap $g_p$, the seed concepts $C_p$, the
five-field reference idea $y^{\ast}_p$ and the signature terms $F_p$. The seed concepts must be
pre-existing, widely used notions, and the paper's own coinages are excluded so that the input
gives nothing away. Ten references with abstracts are sampled from Semantic Scholar and shown
to the teacher as initial context. The teacher is also GLM-5.1 at temperature 0.7, runs for at
most three turns with at most three retrieval calls, and retrieves through a tool wrapped by a
publication-date cutoff derived from the anchor paper, so no result that postdates the paper
can enter the trace.

The constraints $\Phi$ each block one leakage mode. Forbidding hindsight phrasing such as
``ultimately'' or ``the answer is'' prevents the chain from reading as a reconstruction.
Requiring every operator application to be entailed by the immediately preceding text blocks
unexplained jumps toward the target. Deriving queries from the current reasoning state, never
from the paper's signature terms, blocks searching for the answer. Requiring an explicit question
before each tool call and a statement of what the result changed afterwards keeps retrieval
evidence-driven. Presenting the final naming as a comparison among alternatives prevents the
true name from appearing as a foregone conclusion.

\textbf{Filtering.} Rule-based filtering covers a bilingual blacklist of hindsight phrases, the
occurrence of any signature term of length at least four inside a retrieval query, four-digit
years at or beyond the cutoff year, and structural validity, including a parseable five-field
answer, a minimum length and a non-trivial proposed method. The alignment check requires the
final title to match the reference exactly and the remaining four fields to exceed a content
similarity threshold. Of the 175{,}785 parsed papers, 161{,}047 trajectories survive the
cascade, a yield of 91.6\%. The dominant rejection cause is the occurrence of a signature term,
and \Cref{sec:leakage-app} reports what the filters catch and what residual leakage remains.

\begin{table}[h]
\centering
\caption{Composition of the anchor corpus. Left: the CCF venue list used for filtering. Right:
the ten venues contributing the most anchor papers; venue-level counts are taken before
cross-venue deduplication, so a paper indexed under two venues is counted in both.}
\label{tab:venues}
\footnotesize
\setlength{\tabcolsep}{4pt}
\begin{tabular}{@{}lccc@{}}
\toprule
\textbf{CCF rank} & Conf. & Journals & Papers \\
\midrule
A & 58 & 37 & 75{,}563 \\
B & 132 & 113 & 72{,}285 \\
C & 196 & 145 & 43{,}983 \\
\midrule
Total & 386 & 295 & 191{,}831 \\
\bottomrule
\end{tabular}
\hspace{4pt}
\begin{tabular}{@{}lc@{}}
\toprule
\textbf{Venue} & Papers \\
\midrule
NeurIPS & 7{,}207 \\
CVPR & 6{,}572 \\
ACL & 5{,}567 \\
ICRA & 5{,}179 \\
TPAMI & 4{,}070 \\
EMNLP & 3{,}829 \\
ICCV & 3{,}677 \\
TOG & 3{,}560 \\
IROS & 3{,}536 \\
ICIP & 3{,}525 \\
\bottomrule
\end{tabular}
\end{table}

\subsection{Supervised Fine-Tuning}

\begin{table}[h]
\centering
\caption{SFT hyperparameters.}
\label{tab:hparams}
\footnotesize
\begin{tabular}{@{}ll@{}}
\toprule
Backbone & Qwen3-8B \\
Framework & LLaMA-Factory \\
Training data & 161{,}047 trajectories \\
Tuning & Full-parameter, DeepSpeed ZeRO-3 \\
Context length & 16{,}384 \\
Learning rate & $1\times10^{-5}$, cosine, warmup 0.03 \\
Epochs & 5 \\
Global batch size & 128 (8 GPUs $\times$ 1 $\times$ grad.\ accum.\ 16) \\
Precision & bf16, FlashAttention-2 \\
Loss masking & tool responses and prompt masked \\
Packing & disabled \\
\bottomrule
\end{tabular}
\end{table}

Trajectories are linearized into ChatML. The system turn states the agent's role; the user
turn carries the operator specification, the tool schema, the research gap, the core
concepts, and the seed references. Assistant turns hold the \texttt{<think>} reasoning plus
optional \texttt{<tool\_call>}; tool results return as user turns wrapped in
\texttt{<tool\_response>} and are excluded from the loss. The final assistant turn ends with
\texttt{<answer>} containing the five-field JSON.

\section{Evaluation Protocol}
\label{sec:eval}

\begin{table*}[t]
\centering
\caption{The main comparison judged by Claude Opus 5.5, on the items it scored for every method
(InnoEval $n=28$, LiveIdeaBench $n=143$). Marks as in \Cref{tab:main}.}
\label{tab:opus}
\small
\setlength{\tabcolsep}{3.6pt}
\begin{tabular}{@{}lcccccc|cccc@{}}
\toprule
& \multicolumn{6}{c|}{\textbf{InnoEval} (5-persona panel)} & \multicolumn{4}{c}{\textbf{LiveIdeaBench} (22 disciplines)} \\
\cmidrule(lr){2-7}\cmidrule(lr){8-11}
\textbf{Method} & Clar. & Nov. & Val. & Feas. & Sig. & Total & Orig. & Feas. & Clar. & Total \\
\midrule
Si et al.~\cite{si2025can}                   & 5.72 & 5.18 & 4.78 & 4.84 & 5.58 & 5.22 & 4.59 & 4.45 & 6.38 & 5.14 \\
ResearchTown~\cite{yu2024researchtown}       & \underline{6.17} & \underline{5.39} & \underline{5.19} & 4.99 & \underline{6.01} & \underline{5.55} & 4.03 & 4.06 & 5.59 & 4.56 \\
Co-Scientist~\cite{gottweis2026accelerating} & 5.38 & 4.90 & 5.15 & \underline{5.84} & 5.41 & 5.34 & \underline{5.06} & 3.95 & 6.48 & 5.16 \\
AI-Researcher~\cite{tang2025ai}              & 5.75 & 5.01 & 5.11 & 5.14 & 5.76 & 5.35 & 4.86 & \textbf{5.10} & \textbf{6.83} & \underline{5.59} \\
\midrule
\textbf{CreaThink (ours)} & \textbf{7.17}$^{\star}$ & \textbf{5.69}$^{\star}$ & \textbf{5.77}$^{\star}$ & \textbf{6.23}$^{\star}$ & \textbf{6.18} & \textbf{6.21}$^{\star}$ & \textbf{5.33} & \underline{4.73} & \underline{6.78} & \textbf{5.61} \\
\bottomrule
\end{tabular}
\end{table*}

\begin{figure*}[t]
    \centering
    \includegraphics[width=\linewidth]{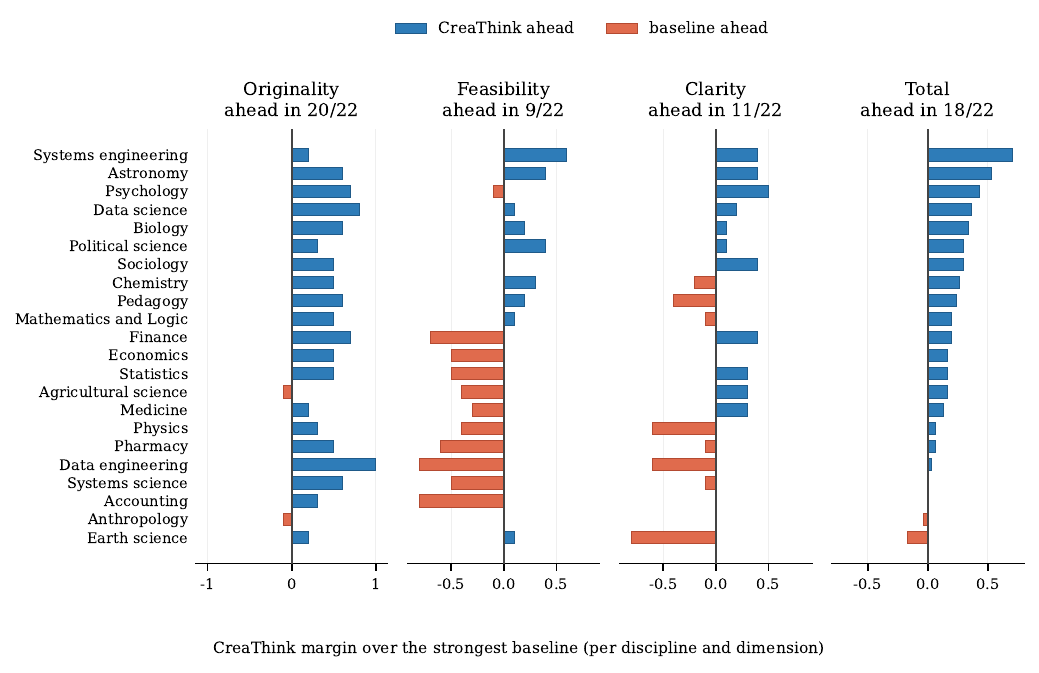}
    \caption{The per-discipline comparison of \Cref{fig:discipline} on all four LiveIdeaBench
    dimensions. Each bar is CreaThink's margin over the strongest of the four baselines in that
    discipline and on that dimension. The feasibility and clarity panels locate the deficits
    that \Cref{sec:feas} analyzes.}
    \label{fig:discipline-full}
\end{figure*}

\subsection{Judging}

Both benchmarks are scored under their official protocols. The judge model is GLM-5.3 for every method and every benchmark, with temperature
0; Claude Opus 5.5 is run with the identical prompts as a second judge (\Cref{sec:judges}).
Ideas that fail to parse, such as an empty proposal left by a failed reformatting call or a
fragment where the 100-word idea should be, are not scored as low-quality ideas. They are
regenerated with each method's own code, or for the reformatting step re-formatted with the
same fixed model, identically for every method; anything still failing after three attempts
is excluded from every method's mean.

For InnoEval, the official protocol scores five dimensions, namely clarity, novelty,
validity, feasibility, and significance, each 0 to 10, from the viewpoint of several reviewer
personas. We use the first five personas of the official configuration, which span a hawkish
senior reviewer, a supportive mentor, a time-pressed reviewer, a domain specialist, and an
empiricist, and keep the official dimension definitions verbatim. A single judge call
role-plays the full panel and returns all five personas times five dimensions; the idea's
score on a dimension is the mean over personas, and the total is the mean over dimensions.
Judges are told the object under review is an idea rather than an executed paper, and to
score content rather than language.

For LiveIdeaBench we use the official critic prompt verbatim, which scores originality,
feasibility, and clarity from 1 to 10 with the total being their mean, one call per idea. The
benchmark's model-level fluency and flexibility aggregates are not computed.

\subsection{Baselines}

All four baselines are re-implemented against a common interface so that they consume the
same research question and emit the same five-field output, with backbone selection exposed
through one environment variable. Si et al.\ over-generates candidates, deduplicates, and
ranks by pairwise comparison. ResearchTown constructs author profiles and runs a community
brainstorming graph. Co-Scientist runs generation, reflection, tournament ranking, and an
evolution step. AI-Researcher analyzes resources and generates candidate directions before
selecting one. A shared reformatting step converts each system's native output into the
common five-field schema using one fixed model, identical for all methods including ours.

Two settings keep the LiveIdeaBench ports symmetric. The test-design axis of the
AI-Researcher port asks how the claim would be tested with realistic resources, as in the
method's own description and in our InnoEval port, with no restriction to language-model
experiments. Every method, including ours, passes through the benchmark's hard 100-word
truncation before judging.

\section{Second Judge: Claude Opus 5.5}
\label{sec:judges}

We scored every output in the main comparison a second time with Claude Opus 5.5, using the
same prompts at temperature 0. Opus belongs to a different model family than every generator.
Its provider's content filter declines to score ideas that describe concrete biological,
chemical or medical procedures, so it scores only part of each method's outputs: on
LiveIdeaBench 168 of 220 for CreaThink, 191 for AI-Researcher, 183 for Co-Scientist, 168 for Si et
al.\ and 203 for ResearchTown, and on InnoEval 43 to 49 of 50 per method. Judged by GLM-5.3,
the ideas Opus declines are no weaker than the ones it scores for any method, so Opus means
understate every method.

\Cref{tab:opus} reports Opus on the items it scored for every method in the table, which is
28 InnoEval questions and 143 LiveIdeaBench keywords. On InnoEval the picture matches the main
text: CreaThink leads all five dimensions, four of them significantly, with a total of 6.21 against
5.55 for ResearchTown, the strongest baseline. On LiveIdeaBench CreaThink leads originality and, by 0.02, the total,
and trails AI-Researcher on feasibility by 0.37. On the items both judges scored for every method, the two judges order the methods' totals
identically in 9 of 10 InnoEval pairs and all 10 LiveIdeaBench pairs; the exception,
ResearchTown against AI-Researcher, is a pair GLM-5.3 separates by 0.04. GLM-5.3 rates every
method higher in absolute terms, so the judges agree on ranking and differ on scale, and the
paired intervals in the main text are the quantities to compare.

\section{Human Evaluation Protocol}
\label{sec:humaneval}

This section specifies the human study of \Cref{sec:human}. All design choices below were fixed
before any rating was collected.

\textbf{Scope and systems.} The study uses the 47 InnoEval questions of \Cref{tab:main}, every one
of which is derived from a machine-learning paper. We compare CreaThink with ResearchTown and
AI-Researcher, the two baselines with the highest totals in \Cref{tab:main}, so the comparison is
against the strongest competitors rather than the average one. The proposals are exactly those
scored in \Cref{tab:main}; nothing is regenerated for the study.

\textbf{Raters.} Nineteen raters took part. Each holds or is pursuing a PhD in AI and has at least
one first-author paper at a major AI venue (e.g.\ NeurIPS, ICML, ICLR, ACL, CVPR or AAAI). No
rater is an author of this paper or was involved in building any of the systems. Raters were
told only that the proposals come from different AI systems; they were not told which system
is ours or how many systems are involved. Each rater declared the AI sub-areas in which they
are comfortable reviewing (reinforcement learning; generative models; LLM reasoning and
alignment; graph and relational learning; learning theory and optimization; vision and
multimodal learning; AI for science; trustworthy ML), and questions were assigned only to
raters who declared the matching sub-area.

\textbf{Assignment and procedure.} A \emph{set} is one question with its three proposals, shown in
the shared five-field format produced by the common reformatting step of the main comparison
and labelled A, B and C with no indication of the producing system. Each of the 47 sets is
rated by three different raters, giving 141 set ratings and 423 proposal ratings. The order of
the three proposals within a set is randomized independently for each rater. Each rater
receives seven or eight sets in random order, never the same question twice.

\textbf{Instructions.} \Cref{fig:human-instr} reproduces the instructions given to every rater.

\begin{figure*}[t]
\centering
\begin{tcolorbox}[
    title={Instructions for raters},
    colback=white,
    boxrule=0.5pt,
    left=5pt, right=5pt, top=3pt, bottom=3pt,
    fonttitle=\bfseries\sffamily,
    width=\textwidth
]
\scriptsize
\textbf{Your task.} Each set contains one research question from AI and three research
proposals (A, B, C) written for it by different AI systems. Read the question and all three
proposals before giving any score. Then score each proposal on the six criteria below and
briefly justify your scores. Score each proposal on its own merits against the scale, not
relative to the other two.

\smallskip
\textbf{Scale.} Every criterion uses integers from 1 to 10.
1--2: fundamentally flawed or no contribution. 3--4: major problems. 5--6: reasonable but
ordinary, or with notable weaknesses. 7--8: clearly good; worth pursuing. 9--10: exceptional;
would stand among the best submissions at a major AI venue. Use the whole scale.

\smallskip
\begin{tabular}{@{}p{0.13\textwidth}p{0.83\textwidth}@{}}
\textbf{Clarity} & Are the problem, the core idea and the method stated precisely enough that an expert could begin implementing it? Judge the precision of the content, not the polish of the writing. \\
\textbf{Novelty} & Does the core idea depart substantially from existing work, through a new problem, perspective or technique? 10: the mechanism has not been proposed and is a clear departure. 1: the core mechanism is already published. Sharing a topic with prior work is not a lack of novelty. \\
\textbf{Validity} & Is the idea technically sound: correct reasoning, well-founded assumptions, a method that would plausibly achieve what it claims, no logical gaps? \\
\textbf{Feasibility} & Could a capable research team carry the work out with realistic data, compute and about a year of effort, and do the proposed experiments actually test the claims? \\
\textbf{Significance} & If the work succeeds, how much would it matter to the field and beyond? \\
\textbf{Overall} & Your overall assessment of the proposal as a research plan: how much would you want to see this work done? This is not an average of the other five. \\
\end{tabular}

\smallskip
\textbf{Justification.} For each proposal, state in one to three sentences the main strength or weakness behind your scores.

\smallskip
\textbf{Rules.} (1) Judge the idea, not the prose: do not reward or penalize a proposal for its length or writing
style. (2) You may search the literature (Google Scholar, Semantic Scholar, arXiv) to check novelty; if you find a
paper that already proposes a proposal's core mechanism, paste its title in the comment field. (3) Do not use
ChatGPT or any other AI assistant to read, summarize or judge the proposals. (4) Do not discuss the proposals with
other raters. (5) If a proposal is unintelligible or broken, score it as it stands and say so in the comment
field.
\end{tcolorbox}
\caption{Instructions shown to every human rater, verbatim.}
\label{fig:human-instr}
\end{figure*}

\textbf{Aggregation.} A proposal's score on each criterion is the mean of its three raters, and
a system's score is the mean over the 47 questions.

\section{The Feasibility Gap on LiveIdeaBench}
\label{sec:feas}

AI-Researcher's small feasibility lead on LiveIdeaBench comes from what it proposes rather than
from more executable versions of the same proposals. We labelled every test idea from both
methods by the kind of study it proposes, with the method name hidden. AI-Researcher recasts
38\% of the keywords as a study of a machine-learning system, for example turning the keyword
algebra into training small transformers on Cayley tables, against 4\% for CreaThink, which answers
each keyword within its own discipline. On those keywords AI-Researcher receives 5.98 for
feasibility against 5.61 for CreaThink, and they account for 97\% of the overall gap. On the 135
keywords where both methods propose natural- or social-science work, feasibility is level, 5.51
against 5.50, while CreaThink still leads originality by 0.53 and the total by 0.19, both
significantly. The residual difference is therefore a choice of which science to propose, and
the benchmark does not require an idea to stay within the keyword's field.

\begin{figure}[t]
    \centering
    \includegraphics[width=\linewidth]{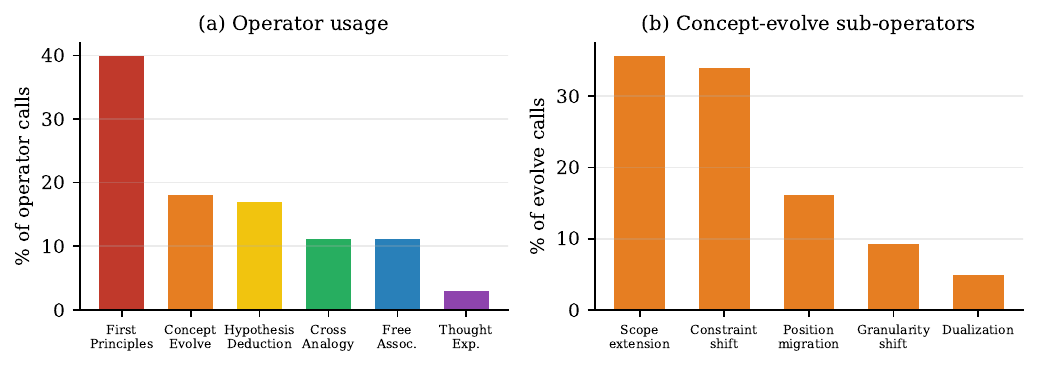}
    \caption{Operator statistics over the synthesized corpus. Left: all six operators are
    used and the distribution does not collapse. Right: within \texttt{concept\_evolve}, all
    five declared sub-operators appear.}
    \label{fig:opstats}
\end{figure}

\begin{table}[t]
\centering
\caption{Operator usage of the trained model on the two test sets, as a share of all operator
calls, with per-trace statistics below. Training shares are from the synthesized corpus.}
\label{tab:opsinfer}
\footnotesize
\setlength{\tabcolsep}{4pt}
\begin{tabular}{@{}lccc@{}}
\toprule
\textbf{Operator} & Training & InnoEval & LiveIdeaBench \\
\midrule
\texttt{first\_principles}     & 39.9\% & 33.7\% & 21.2\% \\
\texttt{thought\_experiment}   &  3.0\% & 10.8\% & 16.1\% \\
\texttt{hypothesis\_deduction} & 16.9\% & 13.3\% & 17.9\% \\
\texttt{free\_association}     & 11.1\% & 10.2\% & 14.0\% \\
\texttt{cross\_analogy}        & 11.1\% & 14.2\% & 16.6\% \\
\texttt{concept\_evolve}       & 18.0\% & 17.6\% & 14.2\% \\
\midrule
concepts per trace   & 5.9 & 6.9 & 2.2 \\
operators per trace  & --  & 6.5 & 5.5 \\
retrievals per trace & 2.6 & 1.3 & 0.0 \\
\bottomrule
\end{tabular}
\end{table}

\section{Prior-Art Check}
\label{sec:priorart}

To test whether the generated ideas are actually new rather than restatements of published
work, we run a retrieval-based prior-art check on every idea of CreaThink and of the strongest
baseline of each benchmark, with an identical pipeline and a single judging pass. For each
idea, GLM-5.3 first condenses it into one core claim, the mechanism applied to a problem for a
purpose, and writes three differently-phrased literature queries: one in the idea's own terms,
one in standard field terminology, and one combining mechanism and problem. Each query
retrieves the ten most relevant Semantic Scholar results; after deduplication, the ten
highest-ranked candidates with abstracts are kept. The judge then reads the idea and every
candidate abstract and issues a verdict per paper, judging the mechanism rather than the topic:
\textsc{same} if the paper already proposes the same core mechanism for essentially the same
problem, \textsc{overlap} if the claim is a minor variant or direct special case of the
paper's mechanism, and \textsc{related} otherwise. An idea is counted as anticipated if any
candidate is \textsc{same}, as partially overlapping if any is \textsc{overlap}, and as novel
otherwise.

\begin{table}[t]
\centering
\caption{Prior-art check. Share of ideas whose core mechanism a retrieved paper already
proposes (anticipated), overlaps with (partial), or does not anticipate (novel).}
\label{tab:priorart}
\footnotesize
\setlength{\tabcolsep}{4pt}
\begin{tabular}{@{}llccc@{}}
\toprule
\textbf{Benchmark} & \textbf{Method} & Anticipated & Partial & Novel \\
\midrule
InnoEval & ResearchTown & 10.2\% & 71.4\% & 18.4\% \\
InnoEval & CreaThink & \textbf{6.0\%} & 70.0\% & \textbf{24.0\%} \\
\midrule
LiveIdeaBench & AI-Researcher & 9.5\% & 60.9\% & 29.5\% \\
LiveIdeaBench & CreaThink & \textbf{4.5\%} & 60.9\% & \textbf{34.5\%} \\
\bottomrule
\end{tabular}
\end{table}

\Cref{tab:priorart} reports the result. CreaThink's ideas are anticipated by a retrieved paper
at about half the rate of the strongest baseline on both benchmarks, and lead in the share of
ideas with no mechanism-level overlap at all. Spot checks confirm the verdicts are substantive:
the clearest anticipated case on LiveIdeaBench is AI-Researcher re-deriving the published
photomolecular effect, for which the judge cites five prior papers including the original
study, while a CreaThink proposal on learning Lagrangians from positions alone is correctly
matched to recent work on discrete forced Lagrangians. As any retrieval-based audit, the
absolute rates are optimistic, since work the queries fail to surface cannot be found, but the
pipeline, queries and judge are identical for every method, so the comparison across methods is
on equal footing.

\section{Executing a Generated Idea}
\label{sec:execution}

The prior-art check asks whether generated ideas are new; this experiment asks whether one of
them works. We selected from the InnoEval test proposals by two criteria: the idea must be
verifiable without model training, and its core claim must be testable with public data and
API access alone. The selected proposal, MetaAlign, argues that a model should arbitrate
between fast intuitive answering and slow deliberate reasoning through a calibrated confidence
readout, and makes a specific design commitment: the readout must be calibrated on
\emph{empirical} labels, the agreement rate among $k$ sampled direct answers, because the
model's own verbalized confidence is unreliable.

\textbf{Instantiation.} We test the mechanism training-free on all 500 problems of MATH-500
with GLM-5.2, whose thinking mode can be disabled. For each problem we collect one greedy
direct answer with a verbalized confidence statement, $k=4$ sampled direct answers at
temperature 1, and one answer in thinking mode. Answers are scored against ground truth with
a symbolic math checker. All gating policies are then simulated offline from this one set of
generations: a policy answers directly when its confidence signal clears a threshold
$\tau$ and upgrades to thinking mode otherwise, paying both costs on upgraded problems.

\begin{table}[h]
\centering
\caption{Policies on MATH-500 with GLM-5.2. Delib.\ is the fraction of problems upgraded to
thinking mode; tokens are completion tokens per problem, including the $k=4$ samples where the
empirical gate is used. Random mixing upgrades the same fraction of problems without a signal;
the difficulty oracle upgrades the problems with the highest MATH difficulty level first, a
label unavailable at deployment; majority vote answers with the most frequent of the five
direct answers.}
\label{tab:metaalign}
\small
\setlength{\tabcolsep}{4pt}
\resizebox{\columnwidth}{!}{%
\begin{tabular}{@{}lccc@{}}
\toprule
\textbf{Policy} & \textbf{Delib.} & \textbf{Accuracy} & \textbf{Tokens} \\
\midrule
Always intuition        & 0\%   & 51.6\% & 14 \\
Always deliberation     & 100\% & 94.8\% & 2{,}751 \\
Majority vote of 5 answers & 0\% & 51.0\% & 70 \\
Random mixing           & 46\%  & 71.5\% & 1{,}280 \\
Difficulty oracle       & 46\%  & 77.0\% & 1{,}883 \\
Verbalized gate (best $\tau$) & 37\%  & 73.0\% & 2{,}068 \\
Empirical gate, $\tau{=}0.6$  & 46\%  & \textbf{85.8\%} & 1{,}931 \\
Empirical gate, $\tau{=}0.8$  & 61\%  & \textbf{91.2\%} & 2{,}300 \\
\bottomrule
\end{tabular}}
\end{table}

\textbf{Results.} \Cref{tab:metaalign} compares the policies. The two modes span a real
trade-off: direct answers cost 14 tokens at 51.6\% accuracy, thinking costs 2{,}751 tokens at
94.8\%, with the gap widest on level-5 problems (25\% vs.\ 87\%). The empirical readout
separates right from wrong intuitive answers well (AUROC 0.877; mean agreement 0.86 on
problems the direct answer gets right, 0.35 on those it gets wrong). Verbalized confidence
does not: 96\% of problems receive a self-reported confidence of at least 0.95, and within
the $[0.95, 0.99)$ bucket only 29\% of direct answers are correct (AUROC 0.679). At every deliberation rate, gating on the empirical signal beats random mixing, verbalized
confidence and even routing by the ground-truth difficulty level: at 46\% it adds 14.3 points
over random mixing and 8.8 over the difficulty oracle. Majority voting over the same five
direct answers does not help (51.0\%), so the samples are valuable as a signal for when to
think, not as extra answers. Measured against cost, the gate needs 1{,}918 tokens per problem
to reach 85\% accuracy, against 2{,}134 for random mixing, 2{,}324 for the difficulty oracle and
2{,}459 for verbalized confidence, and 2{,}256 tokens to reach 90\%, against 2{,}453, 2{,}551
and 2{,}625. Below about 1{,}400 tokens per problem, where accuracy stays under 75\%, random
mixing is marginally cheaper, because the gate upgrades the hardest problems first and their
deliberation is the longest. The gate's allocation follows difficulty
without being told it: at a 46\% deliberation rate it upgrades 16\%, 26\%, 39\%, 52\% and
69\% of level-1 to level-5 problems and catches 80\% of the wrong direct answers. Both of the proposal's testable claims --- that a
calibrated gate traces a better accuracy--cost frontier than any fixed or random policy, and
that the calibration must come from empirical agreement rather than verbalized confidence ---
hold in this instantiation.

\section{Leakage Audit}
\label{sec:leakage-app}

The central risk of oracle guidance is that the teacher's knowledge of the destination leaks
into the training signal, teaching the student to assert conclusions it cannot derive; this
failure mode is documented for teachers conditioned on privileged
information~\cite{kim2026why}. Rule-based filtering rejects 8.5\% of rollouts, with
forbidden-term occurrence the dominant cause, followed by missing or unparseable answers,
insufficient method detail, and under-length traces.

On a separately instrumented pilot with a strengthened two-stream variant, where the
oracle-conditioned stream emits only a direction-setting question and a second stream reasons
without ever seeing the ground truth, forbidden terms appeared in none of the oracle-stream
steps and none of the questions passed forward, versus 5.0\% of steps in the unguided stream;
that leakage originated from the model's own retrieval and was caught in full by the
rule-based filter. A sampled LLM-based semantic audit surfaces a category the rules miss:
judgments defensible only if one already knows the answer, present in 2 of 10 sampled
trajectories even when no forbidden string appears. The auditor is required to locate
verbatim evidence for each alleged violation and judgments without evidence are discarded; it
also flags operator mislabelling, most commonly tagging an ordinary derivation as
\texttt{first\_principles}. We regard the residual semantic leakage as the most important
open weakness of the pipeline.

\section{Trajectory and Operator Statistics}
\label{sec:ops}

\subsection{The Synthesized Corpus}

A trajectory averages 5.9 concept anchors, 2.6 retrieval calls, and 6.4k characters of
reasoning across 3.2 assistant turns. \Cref{fig:opstats} shows the operator distribution:
\texttt{first\_principles} leads at 39.9\% of operator calls, which is expected since
trajectories typically open by reducing the seed concept, followed by
\texttt{concept\_evolve} at 18.0\%, \texttt{hypothesis\_deduction} at 16.9\%,
\texttt{cross\_analogy} and \texttt{free\_association} at 11.1\% each, and
\texttt{thought\_experiment} at 3.0\%. Within \texttt{concept\_evolve}, scope extension and
constraint shift dominate while granularity shift and dualization are rarest. Rebalancing the
operator distribution during synthesis is an available lever we have not yet used.

\subsection{Operator Usage at Inference Time}
\label{sec:ops-infer}

\Cref{tab:opsinfer} compares how the GLM-5.3 backbone uses the operators on the two test sets
against the training distribution. Three observations stand out. First, the model adapts the
mix to the task rather than reproducing the training frequencies: full proposals on InnoEval
keep the training profile, with \texttt{first\_principles} dominant and long chains of about
seven concepts, while the hundred-word ideas of LiveIdeaBench use shorter chains of about two
concepts with a nearly uniform operator mix and no retrieval. Second, the most frequent
operator pairs are meaningful compositions rather than noise. On InnoEval the top pairs are
repeated \texttt{first\_principles}, \texttt{first\_principles} followed by
\texttt{thought\_experiment}, and \texttt{concept\_evolve} followed by
\texttt{hypothesis\_deduction}, which is the deepen-then-verify pattern the gated attention
example illustrates; on LiveIdeaBench the dominant pair is \texttt{first\_principles} followed
by \texttt{free\_association}, reduction then jump, which matches the benchmark's demand for a
quick original angle on a single keyword. Third, quality is not bought by length: the
correlation between the number of operator calls in a trace and the judged total is weak on
both benchmarks, $-0.14$ on InnoEval and $+0.08$ on LiveIdeaBench, so which moves are made,
not how many, carries the gains reported in \Cref{sec:exp}.

\begin{table}[t]
\centering
\caption{Concept paths recovered for historical problems, with the model restricted to
period knowledge. Operators: FP = first principles, TE = thought experiment, FA = free
association, CA = cross analogy.}
\label{tab:cases}

\scriptsize
\setlength{\tabcolsep}{3pt}
\renewcommand{\arraystretch}{1.15}

\begin{tabularx}{\columnwidth}{
    @{}
    >{\raggedright\arraybackslash}p{0.30\columnwidth}
    >{\raggedright\arraybackslash}X
    @{}
}
\toprule
\textbf{Problem} & \textbf{Concept path and convergence} \\
\midrule

Genetic material (1952)
& [protein structural diversity]
$\xrightarrow{\text{FP}}$ [faithful replication]
$\xrightarrow{\text{TE}}$ [1-D DNA composition]
$\xrightarrow{\text{FA}}$ [complementarity and coding]
$\rightarrow$ \textit{complementary base-pairing helix} \\
\midrule

Electrodynamics of moving bodies (1904)
& [Newtonian absolute space-time]
$\xrightarrow{\text{FP}}$ [Maxwell's equations]
$\xrightarrow{\text{TE}}$ [rotational invariance]
$\xrightarrow{\text{CA}}$ \textit{spacetime interval invariance} \\
\midrule

Blackbody radiation
& [continuous energy integration]
$\xrightarrow{\text{FP}}$ [classical statistical thermodynamics]
$\xrightarrow{\text{TE}}$ [continuous EM waves]
$\xrightarrow{\text{CA}}$ [energy quantization]
$\rightarrow$ \textit{energy quanta} \\
\midrule

Continental configuration
& [coastline geometry]
$\xrightarrow{\text{FP}}$ [fixed-crust geophysics]
$\xrightarrow{\text{FP}}$ [isostasy]
$\xrightarrow{\text{CA}}$ [mantle rheology]
$\xrightarrow{\text{TE}}$ [thermal convection]
$\rightarrow$ \textit{convective rafting} \\
\midrule

Communication over noisy channels
& [continuous analog signals]
$\xrightarrow{\text{FP}}$ [channel noise]
$\xrightarrow{\text{TE}}$ [transmission distortion]
$\xrightarrow{\text{CA}}$ [measure of uncertainty]
$\xrightarrow{\text{FA}}$ [error-free limit]
$\rightarrow$ \textit{information entropy} \\
\midrule

Limits of formal systems
& [formal axiomatic systems]
$\xrightarrow{\text{FP}}$ [arithmetic self-reference]
$\xrightarrow{\text{CA}}$ [consistency and completeness]
$\rightarrow$ \textit{arithmetized incompletability} \\
\midrule

Decision problem
& [Entscheidungsproblem]
$\xrightarrow{\text{FP}}$ [mechanical computation steps]
$\xrightarrow{\text{FP}}$ [finite-state operations]
$\xrightarrow{\text{TE,FA}}$ \textit{automatic machine} \\

\bottomrule
\end{tabularx}
\end{table}

\section{Qualitative Examples}
\label{sec:cases}

\subsection{Reconstructing Historical Breakthroughs}

As a qualitative probe, we posed ten historical scientific problems with the model
constrained to the knowledge of the period and inspected the concept paths.
\Cref{tab:cases} lists seven. The trajectories recover the structure of the original
discoveries, converging on complementary base pairing for the 1952 genetic-material problem
and on interval invariance for the 1904 electrodynamics problem. These are reconstructions
under heavy hindsight, since the problems and their framings are themselves historically
selected and the target mechanisms are among the best-known results in science, so they are
evidence about the form of the reasoning rather than a claim of rediscovery.

\subsection{Trajectory Format}
\label{sec:format}

The abridged trajectory below shows the surface form that both the teacher emits and the
student learns: the concept anchor, in-place deepening, a date-truncated retrieval call, a
labelled transition operator, and the final naming convergence with alternatives. Tool
responses are masked from the training loss.

\begin{figure}[h]
\centering
\begin{tcolorbox}[
    breakable,
    title={CreaThink trajectory (abridged)},
    colback=white,
    boxrule=0.5pt,
    left=4pt, right=4pt, top=3pt, bottom=3pt,
    fonttitle=\bfseries\sffamily,
    width=\linewidth
]
\footnotesize
\tagConcept{concept}Softmax Attention\tagConcept{/concept}

\tagDeepen{first\_principles}

Softmax outputs a probability distribution: all weights non-negative, summing to one. The
model must allocate its entire attention budget every step. It has no option to attend to
nothing.

\tagDeepen{/first\_principles}

\medskip
\textit{Therefore any fix preserving normalization treats the symptom. The constraint itself
must be broken.}

\medskip
\tagConcept{concept}Gating Mechanism\tagConcept{/concept}

\tagTool{tool\_call}

\{"name": "semantic\_scholar\_search", "arguments": \{"query": "gating mechanism attention
output sparsity"\}\}

\tagTool{/tool\_call}

\resultblock{
\tagResult{tool\_response}

(retrieved papers, masked from the loss)

\tagResult{/tool\_response}
}

\medskip
\tagShift{concept\_evolve} [position migration]

Gating is established in FFN layers; migrate it to the attention output position.

\tagShift{/concept\_evolve}

\medskip
\tagDeepen{hypothesis\_deduction}

Hypothesis: element-wise gating on the attention output yields non-linearity, input-dependent
sparsity, and removal of the sink. Each consequence is independently measurable, hence
refutable.

\tagDeepen{/hypothesis\_deduction}

\medskip
\tagShift{new\_concept}

Candidate 1: Sparse SDPA Gating. Descriptive, lacks framing.\\
Candidate 2: Gated Attention. Concise, pairs with Self-Attention.\\
Adopted: Gated Attention.

\tagShift{/new\_concept}
\end{tcolorbox}
\caption{Abridged CreaThink trajectory.}
\label{fig:traj}
\end{figure}